\documentclass{article} %
\usepackage{iclr2027_conference,times}

\usepackage{amsmath,amsfonts,bm}

\def\eqref#1{equation~\ref{#1}}

\def\1{\bm{1}}

\DeclareMathAlphabet{\mathsfit}{\encodingdefault}{\sfdefault}{m}{sl}
\SetMathAlphabet{\mathsfit}{bold}{\encodingdefault}{\sfdefault}{bx}{n}

\usepackage{hyperref}
\usepackage{url}

\usepackage{float}
\usepackage{enumitem} 
\usepackage[utf8]{inputenc} %
\usepackage[T1]{fontenc}    %
\usepackage{booktabs}       %
\usepackage{nicefrac}       %
\usepackage{microtype}      %
\usepackage{xcolor} 
\usepackage{pgfplots}  
\pgfplotsset{compat=1.17}    

\usepackage{amsmath,amssymb, amsfonts}
\renewcommand{\eqref}[1]{(\ref{#1})}

\usepackage[textsize=tiny, textwidth=1.35in]{todonotes}

\usepackage{xcolor} 
\providecolor{revblue}{RGB}{0,0,0}
\providecommand{\rev}[1]{{\color{revblue}#1}}

\usepackage[ruled,vlined,linesnumbered]{algorithm2e}

\usepackage{multirow}
\usepackage{makecell}            %
\usepackage{amssymb}             %
\usepackage[export]{adjustbox}   %
\usepackage[flushleft]{threeparttable}

\newcommand{\ours}{\textsc{MESCO}\xspace}

\newcommand{\best}[1]{\textbf{#1}}          %
\newcommand{\snd}[1]{\underline{#1}}        %
\newcommand{\upa}{\ensuremath{\uparrow}}
\newcommand{\dna}{\ensuremath{\downarrow}}
\newcommand{\tm}[2]{\makecell[r]{#1+\\#2}}

\usepackage{fontawesome5}                          %
\definecolor{codelinkcolor}{RGB}{199,21,133}       %
\newcommand{\codeurl}{https://github.com/JacobBuckelew/MESCO}
\newcommand{\codelink}{%
  \href{\codeurl}{\textcolor{codelinkcolor}{\faGithub\,\texttt{github.com/JacobBuckelew/MESCO}}}}
\hypersetup{pdfborder={0 0 0}}                     %
\usepackage{booktabs}

\title{MESCO: Learning to Solve Large-Scale TSP with Self-Supervision via MCTS Ensembles}

\author{Jacob Buckelew, Jose Paolo Talusan, Abhishek Dubey\\
Vanderbilt University\\
Nashville, TN 37240, USA \\
\texttt{\{jacob.buckelew,jose.paolo.talusan,abhishek.dubey\}@vanderbilt.edu} \\
\And
Aron Laszka \\
Pennsylvania State University \\
University Park, PA 16802, USA \\
\texttt{laszka@psu.edu} %
}

\usepackage{xcolor}
\usepackage{soul}
\usepackage{natbib}

\soulregister\citep7

\NewDocumentCommand{\adcomment}{O{} +m}{%
  \todo[
    color=blue!10,
    linecolor=blue!60,
    bordercolor=blue!60,
    #1
  ]{\textbf{AD:}~#2}%
}

\NewDocumentCommand{\jbcomment}{O{} +m}{%
  \todo[
    color=red!10,
    linecolor=red!60,
    bordercolor=red!60,
    #1
  ]{\textbf{JB:}~#2}%
}

\iclrfinalcopy %
\begin{document}
\maketitle

\begin{abstract}
Many neural methods for solving the Traveling Salesman Problem (TSP) follow the heatmap-guided Monte Carlo Tree Search (MCTS) paradigm, in which a neural network assigns a probability to each edge and MCTS uses those probabilities to guide an improvement search. The strongest of such methods train on solved TSP instances, but at scale, this supervision becomes a bottleneck: exact solvers are intractable beyond a few thousand nodes, and even heuristic solutions cost \rev{nearly an hour of CPU time} per instance at 10,000 nodes. This cost of supervision, rather than model capacity, appears to be the limit, as a recent study found that at 10,000 nodes, a simple heuristic heatmap beats every neural method, including supervised methods. To address the challenge of scale, we introduce MESCO, which derives supervision from an ensemble of short MCTS rollouts run during training. Each rollout follows the model's current heatmap, samples its own search configuration, and runs for a fixed budget instead of a solve time dictated by the instance. Aggregating the edges selected by the rollouts, weighted by the quality of the solutions they produce, yields a heatmap target that is more informative than any individual rollout's tour, and improves as the model does. To our knowledge, MESCO is the first neural heatmap method \rev{whose training targets come from MCTS, the search used at test time, run} inside the training loop. MESCO attains the best reported optimality gaps on TSP problems with 1,000 and 10,000 nodes, 0.51\% and 1.10\%, and is competitive with supervised methods at 500 nodes with a gap of 0.22\%\rev{. It transfers zero-shot to non-uniform instances, and at 10,000 nodes its supervision costs $3.4\times$ less per training instance than solver labels.}\footnote{Code, checkpoints, and heatmaps: \codelink.}
\end{abstract}

\section{Introduction}

The Traveling Salesman Problem (TSP) is a fundamental combinatorial optimization problem, with applications to real-world problems such as vehicle routing and warehouse management~\citep{Laporte_survey, 2024_tsp_survey}. Classical solvers such as Concorde~\citep{concorde} solve TSP instances exactly, but because TSP is NP-hard, obtaining exact solutions becomes intractable for problem sizes beyond a few thousand nodes. Approximation-based methods and metaheuristics such as LKH-3~\citep{lkh} scale far better and remain state-of-the-art in industrial practice. Neural combinatorial optimization (NCO)~\citep{bello_2017, nco_survey} pursues a complementary direction, learning problem structure from data rather than encoding it by hand. NCO amortizes the cost of solving TSP instances into a training phase: once trained, an NCO model produces solutions for new instances quickly, without re-deriving a search strategy for each instance.

For solving large-scale TSP, the heatmap-guided Monte Carlo Tree Search (MCTS) paradigm~\citep{Fu_2021, softdist2024, pan2026beyondheatmap} has recently become a popular choice among NCO methods. In this paradigm, a neural network outputs a probability for each edge of a problem instance, forming a \emph{heatmap}, and MCTS decodes those probabilities to initialize a tour and to bias the $k$-opt swaps that improve the tour. \citet{Fu_2021} introduced this paradigm with Att-GCN, an attention-based graph neural network trained on small TSP instances of 20 and 50 nodes. Since then, supervised discrete denoising diffusion models have become the superior method in this paradigm. DIFUSCO~\citep{sun_difusco} and Fast-T2T~\citep{fastt2t} refine edge probabilities over successive denoising steps, and both are trained by adding noise to a known tour and learning to predict the noise. This scheme requires a known solution for every training example, and since exact solvers cannot provide them beyond a few hundred nodes, both methods rely on LKH-3 instead.

\begin{figure}[tbp]
\centering
\begin{tikzpicture}
\begin{axis}[
    width=0.62\textwidth, height=3.6cm,
    xmin=0.7, xmax=3.3,
    xtick={1,2,3},
    xticklabels={500, 1000, 10000},
    xticklabel style={font=\scriptsize},
    ymin=0, ymax=4.5,
    ytick={0,1,2,3,4},
    yticklabel style={font=\scriptsize},
    ylabel={Gap (\%)},
    ylabel style={font=\scriptsize, yshift=-6pt},
    xlabel={Problem size $N$},
    xlabel style={font=\scriptsize, yshift=4pt},
    grid=major, grid style={gray!15},
    tick align=outside, tick pos=left,
    legend style={
        font=\tiny, draw=none, fill=none,
        at={(1.02,1.0)}, anchor=north west,
        cells={anchor=west}, row sep=0pt,
    },
    every axis plot/.append style={line width=0.7pt, mark size=1.5pt},
]
\addplot[blue!60!black, mark=triangle*, mark options={fill=blue!60!black}]
    coordinates {(1,0.69) (2,1.09) (3,3.03)};   \addlegendentry{Att-GCN}
\addplot[brown!70!black, mark=square*, mark options={fill=brown!70!black}]
    coordinates {(1,0.90) (2,1.53)};            \addlegendentry{UTSP}
\addplot[olive!70!black, mark=diamond*, mark options={fill=olive!70!black}]
    coordinates {(1,0.43) (2,1.11) (3,3.06)};   \addlegendentry{DIMES}
\addplot[cyan!55!black, mark=pentagon*, mark options={fill=cyan!55!black}]
    coordinates {(1,0.43) (2,0.80) (3,2.95)};   \addlegendentry{SoftDist}
\addplot[teal!70!black, mark=*, mark options={fill=teal!70!black}]
    coordinates {(1,0.33) (2,0.53) (3,2.37)};   \addlegendentry{DIFUSCO}
\addplot[orange!85!black, mark=*, mark options={fill=orange!85!black}]
    coordinates {(1,0.12) (2,0.65) (3,4.22)};   \addlegendentry{Fast-T2T}
\addplot[violet!75!black, mark=*, mark options={fill=violet!75!black}]
    coordinates {(1,0.50) (2,0.85) (3,2.14)};   \addlegendentry{GT-Prior}
\addplot[red!80!black, line width=1.3pt, mark=*, mark size=2.0pt,
         mark options={fill=red!80!black}]
    coordinates {(1,0.22) (2,0.51) (3,1.10)};   \addlegendentry{\textbf{\ours{}}}
\end{axis}
\end{tikzpicture}
\vspace{-0.75em}
\caption{\textbf{Optimality gap across different scales of TSP.} On TSP-10000, the best prior method is GT-Prior, a parameter-free distance prior, at $2.14\%$. Our method, \ours, attains $1.10\%$ on TSP-10000. Baseline gaps are from \citet{pan2026beyondheatmap}; UTSP does not report results on TSP-10000.}
\label{fig:gapscale}
\end{figure}
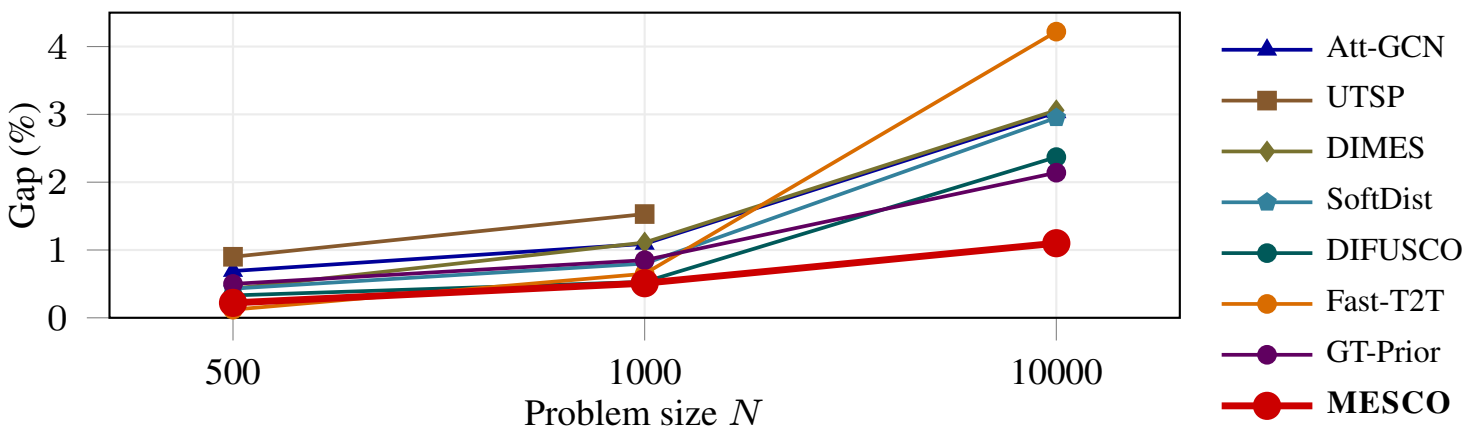

Although supervised diffusion models have succeeded on small problem sizes, their success does not persist at scale. \citet{pan2026beyondheatmap} introduced GT-Prior, a simple heuristic heatmap that assigns a fixed empirical probability to each node's $k$-th nearest neighbors. %
Re-evaluating every heatmap generator under hyperparameter-tuned MCTS, they find that GT-Prior attains the best optimality gap in the paradigm at TSP-10000, ahead of supervised diffusion models. Figure~\ref{fig:gapscale} shows this trend in detail. At 500 nodes, DIFUSCO and Fast-T2T achieve strong performance, but as the problem size increases to 1,000 and 10,000 nodes, their performance degrades significantly. At 10,000 nodes, both Fast-T2T and DIFUSCO perform worse than GT-Prior, a method with no learned parameters.

The cost of supervision plays a key role in this degradation. LKH-3 requires \rev{about $52$ CPU-minutes} to solve a single TSP-10000 instance on our hardware, so DIFUSCO's $6{,}400$-instance training set costs roughly \rev{$5{,}500$} CPU-hours before training begins. For that investment, DIFUSCO attains a $2.37\%$ gap and still lags behind GT-Prior. Label-free methods avoid this cost entirely: DIMES~\citep{qiu2022dimes} uses an RL meta-learning objective and UTSP~\citep{min2023_unsupervised} uses a hand-designed surrogate loss, but they are both outperformed by SoftDist, a simple heuristic heatmap based on the softmax over an instance's distance matrix~\citep{softdist2024}. Neither supervised diffusion nor its label-free alternatives produce high-quality heatmaps at the scales where NCO methods are most desirable.

\paragraph{A diffusion framework for TSP that needs no solutions.} We first address the requirement that makes supervised diffusion expensive. DIFUSCO and Fast-T2T train standard discrete diffusion models, starting the forward process from a known solution, adding noise, and learning to reverse the noise. Their per-step objective depends on a posterior that is available in closed form only because that solution is known and feasible. We propose a framework that does not assume access to known solutions and starts from the noisy solutions themselves. Unlike previous works, we run the full denoising process on a noisy solution conditioned on a TSP problem instance, read the heatmap from the raw probabilities of the final denoising step, and supervise those probabilities directly, comparing sampled heatmaps to heatmap targets. Therefore, our proposed framework is self-supervised, where the supervision is generated from the heatmap output of the denoising process directly. \rev{We keep the denoising network of DIFUSCO and Fast-T2T unchanged; what changes is how it is trained.}

\paragraph{Self-supervision from MCTS ensembles.} Furthermore, we propose a heatmap target generated from MCTS. Using many MCTS rollouts, we form \textit{MCTS ensembles} that, in aggregate, discover the optimal edges needed to form informative heatmap targets. Each search has a random configuration and is seeded by the heatmap the model currently predicts, so the tours they return are individually sub-optimal but explore the solution space differently. We then treat each rollout's choice of successor for a node as a vote, weighting votes by the length of the tour they came from. The resulting target assigns high probability to optimal edges that no individual rollout found. Because every rollout is seeded by the model's own prediction, refreshing the targets periodically closes a loop in which a sharper heatmap yields better-guided searches and those searches yield sharper targets.
To our knowledge, this is the first neural heatmap-guided MCTS solver \rev{in which MCTS, the search used at test time, also generates the training targets, aligning the training signal with the search that is evaluated rather than with solver tours~\citep{softdist2024}.} Our proposed framework, \ours{}, attains the best reported gaps on TSP-1000 and TSP-10000\rev{, transfers zero-shot beyond uniform instances, and at TSP-10000 needs $3.4\times$ less compute per training instance than LKH-3 labels.}

\section{Related Work}
NCO methods for TSP can be divided into construction heuristics, which either learn to build tours autoregressively or output edge probabilities in parallel non-autoregressively, and improvement heuristics, which learn to refine tours. In this paper, we focus on the heatmap-guided MCTS paradigm, a hybrid of non-autoregressive edge probability generation and MCTS-based improvement. Methods in this paradigm can be grouped into two categories: supervised methods and label-free methods. Appendix~\ref{appendix:relatedwork} surveys the broader classes of neural heuristics for TSP in more detail.

\paragraph{Supervised methods.} These methods use a solver to generate labeled training datasets. On small scales, such as TSP-$50$, exact solvers can label large datasets efficiently, but they become intractable beyond a few thousand nodes, so supervised methods fall back on metaheuristics such as LKH-3 and train on tours that are themselves only near-optimal. Att-GCN~\citep{Fu_2021} is an attention-based graph convolutional network (GCN) trained on exact solver solutions at 20 and 50 nodes and generalized to larger instances through graph sampling and merging. More advanced diffusion-based solvers such as DIFUSCO~\citep{sun_difusco} improve heatmap quality through iterative denoising and can generate more informative heatmaps. Additionally, Fast-T2T~\citep{fastt2t} attains competitive quality in fewer denoising steps via self-consistency. Both are trained at scales above $200$ nodes, where optimal tours become prohibitively expensive to obtain, and therefore depend on LKH-3 labels.~\citet{pan2026beyondheatmap} avoid neural networks entirely with GT-Prior, which estimates how often the optimal successor of a node is the node's $k$-th nearest neighbor and assigns that empirical probability to every $k$-th neighbor of a node. GT-Prior does not need learnable parameters and is robust across scales, but its heatmap generation still requires access to solver labels.

\paragraph{Label-free methods.} These methods do not assume access to training solutions, avoiding reliance on a solver. DIMES~\citep{qiu2022dimes} trains with an RL meta-learning objective over an autoregressively factorized solution distribution, while UTSP~\citep{min2023_unsupervised} trains a scattering attention GNN on a hand-crafted TSP-specific surrogate loss, but the objective is inflexible and does not scale beyond TSP-$1000$. Neither method competes with supervised methods at scale~\citep{pan2026beyondheatmap}, and both are outperformed by SoftDist~\citep{softdist2024}, a label-free method that tunes a single temperature parameter over the softmax of the distance matrix. SoftDist is the only method to couple heatmap generation with MCTS, tuning its temperature jointly with MCTS hyperparameters. No NCO method in this paradigm has a comparable mechanism, so all are trained on a surrogate loss decoupled from the tour length MCTS finds, a flaw that has drawn recent criticism of the paradigm~\citep{softdist2024}.

\section{Preliminaries}

\subsection{Problem Description and Heatmap Representation}\label{sec:heatmap}
 
Given a graph $\mathcal{G} = (V, E)$ with $V = \{v_1, \dots, v_N\}$, the objective of the TSP is to find a route that visits each node exactly once with a minimal total distance $L(\pi) = \sum_{i\in V} D_{i,\pi(i)}$, where $D_{ij}$ is the distance between nodes $i$ and $j$ and $\pi(i)$ is the successor of node $i$ in the tour $\pi$. A tour may be represented as a permutation of the $N$ nodes, but methods in the heatmap-guided MCTS paradigm instead represent it as an $N \times N$ matrix $X$, where $X_{ij} = 1$ if the edge from node~$i$ to~$j$ belongs to the tour, and $X_{ij} = 0$ otherwise. A \emph{heatmap} $\Phi$ is the relaxation of this representation, assigning to each edge a score in $[0,1]$, which reflects how likely it is that the edge belongs to an optimal tour. Because $\Phi$ specifies per-edge scores rather than a particular tour, it carries no feasibility guarantee, and MCTS is responsible for constructing a valid tour from it.

Rather than score all $N^2$ edges, we restrict the outgoing edges of each node $i$ to its $K$ nearest neighbors, denoted $\mathcal{N}_K(i)$, so the heatmap is an $N \times K$ matrix. This reduces the representation from $O(N^2)$ to $O(NK)$ and has minimal impact on the quality of the best attainable solution. For example, in the TSP-500 test set, $99.99\%$ of the edges in optimal tours are within each node's $25$ nearest neighbors, and $68\%$ of the optimal edges are within the two nearest neighbors. This concentration on short edges is a strong regularity of Euclidean TSP, and \citet{pan2026beyondheatmap} show that it accounts for much of the heatmap-guided MCTS paradigm's performance: their parameter-free method, GT-Prior, attains the best gap of any heatmap-guided MCTS method on TSP-10000 instances. Thus, a heatmap is only useful insofar as it improves on this nearest-neighbor bias, which means identifying the $32\%$ of optimal successors that distance alone cannot rank highly. Doing so requires a training signal that separates those edges from the many longer ones that do not belong in an optimal tour, and the only signal that has succeeded at scale is a set of pre-solved instances~\citep{sun_difusco, fastt2t}.

\begin{figure}[tbp]
\centering
\includegraphics[width=0.95\textwidth]{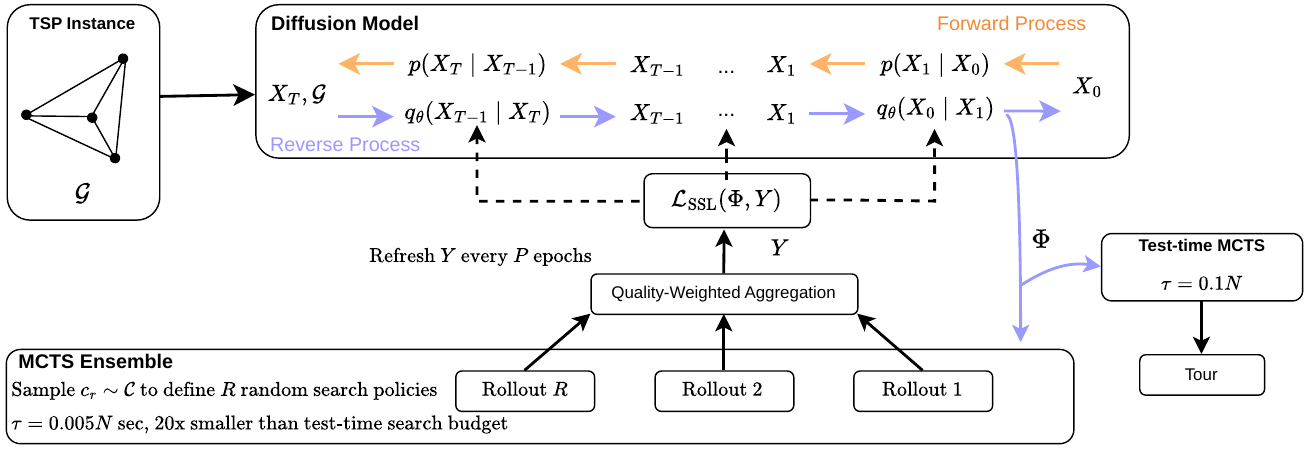}
\caption{\textbf{Overview of \ours{}.} A discrete diffusion model denoises a noisy solution $X_{T}$ for a problem instance $\mathcal{G}$ over $T$ steps, and the probabilities of the final step form the heatmap $\Phi$. At test time, MCTS decodes a tour from $\Phi$ under a budget of $0.1N$ seconds per instance. During training, $\Phi$ instead seeds $R$ short MCTS rollouts, each sampling a search configuration $c_r \sim \mathcal{C}$. A quality-weighted aggregation of chosen edges forms the target matrix $Y$, and $\mathcal{L}_{\mathrm{SSL}}(\Phi, Y)$ propagates through every step of the denoising process. Targets are recomputed every $P$ epochs, so improvements to the heatmap feed back into the rollouts that supervise it.}
\label{fig:overview}
\end{figure}

\subsection{Monte Carlo Tree Search}\label{sec:mcts}
 
MCTS is commonly used to decode TSP heatmaps, with the improvement-based implementation of \citet{Fu_2021} used by most heatmap-guided MCTS methods. Search begins from an initial tour constructed by sampling edges with probability proportional to $\Phi_{ij}$, followed by a 2-opt pass. It then samples $k$-opt moves according to a potential that balances heatmap-derived edge weights against an exploration bonus, accepting any move that shortens the tour and reinforcing the weights of the edges involved. Search restarts from a fresh initial tour whenever no improving move is found, and continues until a budget of $\tau$ seconds has elapsed. Its behavior is governed by six tunable parameters, of which the exploration coefficient $\alpha$ and the reinforcement coefficient $\beta$ are the most consequential; Appendix~\ref{app:mcts} gives the potential and update rules in full, along with the remaining parameters.

\section{Method}

We propose the \ours framework, depicted in Figure~\ref{fig:overview}. Given an instance $\mathcal{G}$, the diffusion model denoises a noisy solution $X_{T}$ over $T$ steps, and the marginals of the final step form the heatmap $\Phi$, from which MCTS decodes a tour at test time under a search budget $\tau$ (in seconds). Most neural heatmap methods decouple search from training, so the network never learns from the tour discovered by MCTS, which is what determines performance at test time.
 
We close this gap with a self-supervision signal derived from MCTS itself. During training, we condition a noisy solution on a problem instance, denoise the solution, and extract the heatmap from the last denoising step. This heatmap then seeds $R$ MCTS rollouts, each sampling its own search configuration and running at a fraction of the test-time budget. Individually these rollouts are weak and they disagree with one another, since a search policy that suits one instance may suit another poorly. That disagreement is what makes them useful in aggregate: edges on which the rollouts converge are those found under many different policies, while edges over which they split are those that the heatmap has yet to resolve. We aggregate these edges into a target matrix also in the form of a heatmap, recomputing this target every $P$ epochs and applying supervision against the model's sampled heatmaps across the full denoising trajectory.
 
Section~\ref{method:ssl} forms the targets, and Section~4.2 gives the diffusion framework and the full training objective; since we supervise the heatmap directly, no discrete solution is required at any point.

\subsection{MCTS Ensembles}\label{method:ssl}

Supervised heatmap-guided MCTS methods depend on a solver such as Concorde or LKH-3 to label their training instances, and the cost of doing so grows with instance size until it dominates the training pipeline. Instead, we propose using MCTS ensembles to generate supervision, avoiding the need to solve TSP instances from scratch. While individual MCTS rollouts may find tours that are sub-optimal, the aggregate targets formed from MCTS ensembles can leverage search diversity to improve heatmap target quality, warranting their use as soft targets for heatmap supervision.

\paragraph{Forming MCTS ensembles.} Given an instance $\mathcal{G}$ and its predicted heatmap $\Phi$, we run $R$ independent MCTS searches, each initialized from $\Phi$ and each allotted a budget of $\tau_{\mathrm{train}}$, which is a fraction of the budget $\tau$ used at test time. MCTS performance also depends strongly on its search parameters~\citep{pan2026beyondheatmap}, and the best configuration varies from model to model. We therefore sample a fresh configuration $c_r$ for each rollout from a space $\mathcal{C}$ over the MCTS parameters listed in Section~\ref{sec:mcts}, which produces diverse searches over the same instance at no additional cost.

\begin{table}[t]
\centering
\caption{\textbf{Target quality against ensemble size at TSP-500.} Targets are built from $R$
rollouts on a uniform prior at $\tau = 0.005N$ seconds each, scored against the optimal tour over $64$ instances. Recall rises steadily with $R$ while the rollout tours barely improve, so the aggregate recovers edges no individual rollout contains.}
\label{tab:ensemble_sweep}
\vspace{2mm}
\setlength{\tabcolsep}{6pt}
\renewcommand{\arraystretch}{1.0}
\footnotesize
\begin{adjustbox}{max width=0.55\textwidth}
\begin{tabular}{@{\hspace{6pt}}rr|rr|rrr@{\hspace{6pt}}}
\toprule
\multirow{2}{*}{$R$} & \multirow{2}{*}{\textsc{Wall} (s) \dna}
 & \multicolumn{2}{c|}{\textsc{Gap} \dna}
 & \multicolumn{3}{c}{\textsc{Target recall} \upa} \\
 & & \textsc{Mean} & \textsc{Best} & R@1 & R@2 & R@5 \\
\midrule
5  & 27.7  & 14.3\% & 8.9\% & 38.67 & 69.18 & 93.19 \\
10 & 55.6  & 14.1\% & 8.1\% & 40.89 & 73.06 & 94.81 \\
20 & 110.5 & 14.1\% & 7.7\% & 42.67 & 76.12 & 96.42 \\
40 & 221.1 & 14.0\% & 7.1\% & 44.06 & 77.95 & 97.35 \\
\bottomrule
\end{tabular}
\end{adjustbox}
\end{table}

\paragraph{Target construction.} Each MCTS rollout $r$ returns a tour $\pi_r$ with length $\ell_r = L(\pi_r)$. From this tour $\pi_r$, we extract for each node $i$ a one-hot indicator $v^{(r)}_{i} \in \{0,1\}^{K}$, which marks the candidate edge selected by $\pi_r$ as the node's successor. Because shorter tours are more reliable evidence, rollouts are combined by a quality-weighted aggregation instead of a uniform average:
\begin{equation}
w_r = \frac{\exp\big(-(\ell_r - \ell_{\min})/(T_q\,\ell_{\min})\big)}
           {\sum_{j=1}^{R}\exp\big(-(\ell_j - \ell_{\min})/(T_q\,\ell_{\min})\big)},
\qquad \ell_{\min} = \min_{1 \le j \le R} \ell_j,
\label{eq:weights}
\end{equation}
so that a rollout's weight depends on its fractional gap to the best tour in the ensemble and the quality temperature $T_q$ controls how sharply weight concentrates on the best rollouts. The target for node $i$ is the weighted sum
\begin{equation}
Y_{i} = \sum_{r=1}^{R} w_r\, v^{(r)}_{i},
\label{eq:target}
\end{equation}
where together, the vectors form a target matrix $Y \in [0,1]^{N \times K}$ with the same shape as $\Phi$. Each row is a probability vector rather than a one-hot encoded indicator, which preserves coverage of optimal edges that are not assigned the highest probability: an edge chosen by every rollout receives probability
close to 1, while an edge chosen by a minority receives probability in proportion to how often it was selected and how good the tours that selected it were.

Table~\ref{tab:ensemble_sweep} shows that ensembles recover optimal edges under a cheap budget even
from a uniform heatmap. We measure target quality by R@$k$, the fraction of nodes whose
optimal-tour successor appears among the $k$ highest-weighted entries of that node's target row.
Increasing $R$ barely improves the mean rollout gap and improves the best-of-$R$ gap only
moderately, but it raises R@$k$ substantially. Recall is what matters for supervision, since a target that covers more optimal edges gives the model more of them to learn from, and the divergence between the two shows that the ensemble is not simply finding better tours but different ones.

\paragraph{Refreshing MCTS targets.} Targets are computed for every instance in the training set and cached before training begins, then recomputed every $P$ epochs from the heatmaps the current model predicts. Each refresh therefore seeds its rollouts with a better prior than the last, closing a feedback loop in which a better heatmap yields better-guided searches and those searches yield better targets. Algorithm~1 in Appendix~\ref{app:alg} gives the procedure in full. Two properties of $Y$ carry over to Section~\ref{method:diffusion}: it is not a discrete solution, since its rows are marginals from which no tour is ever extracted, and it is not fixed, since it changes at every refresh.

\subsection{Discrete Diffusion Framework for TSP Heatmaps}\label{method:diffusion}

The targets of Section~\ref{method:ssl} are probabilities, so any model producing a probability per candidate edge could be trained with them. We use a discrete diffusion model because iterative refinement has proven the stronger architecture here: under identical supervision, the single-pass GCN of \citet{Fu_2021} attains a $0.69\%$ gap at TSP-500 while the diffusion model of \citet{sun_difusco} attains $0.33\%$. \citet{sun_difusco} add noise to tour solutions and learn to predict the added noise, which requires solving each training example from scratch before training; we never construct one, and instead supervise the marginals of the reverse process directly, as described below.

We model heatmap generation with a discrete diffusion process over the sparse edge matrix $X \in \{0,1\}^{N \times K}$ of Section~\ref{sec:heatmap}. A forward process adds Bernoulli noise to a solution over $T$ timesteps, mapping $P(X_0)$ to a uniform stationary distribution $q(X_T)$, and a learned reverse process denoises back to a sample, giving the joint distribution $q_\theta(X_{0:T}) = q(X_T)\prod_{t=1}^{T} q_\theta(X_{t-1} \mid X_t)$. With the solution flattened over the $NK$ candidate edges, noise is applied independently to each entry, $P(X_t \mid X_{t-1}) = \prod_{i} p(X_{t,i} \mid X_{t-1})$, where
\begin{equation}
p(X_{t,i}) =
\begin{cases}
(1-\alpha_t)^{1-X_{t-1,i}} \cdot \alpha_t^{X_{t-1,i}} & \text{if } X_{t,i} = 0,\\[2pt]
(1-\alpha_t)^{X_{t-1,i}} \cdot \alpha_t^{1-X_{t-1,i}} & \text{if } X_{t,i} = 1,
\end{cases}
\label{eq:bernoulli}
\end{equation}
with $\alpha_t = \tfrac{1}{T-t+2}$. The heatmap is read as the marginals of the final denoising
step, $\Phi_{ij} = q_\theta(X_{0,ij} = 1 \mid X_1)$, so that $\Phi \in [0,1]^{N \times K}$ assigns
each candidate edge a probability of belonging to the tour.

\paragraph{Training discrete diffusion models without corrupted pairs.} Supervised diffusion models
are trained by adding noise to a ground-truth tour and learning to invert this noise~\citep{sun_difusco, fastt2t}. Their objective is the standard discrete-diffusion variational bound, whose per-step terms depend on the forward posterior $q(X_{t-1} \mid X_t, X_0)$. That posterior is available in closed form only because $X_0$ is a known, feasible tour from Concorde or LKH-3. Our supervision provides no such $X_0$: the target $Y$ is a set of marginals, and the rollout tours are discarded once $Y$ is formed. \citet{sanokowski2024_diffusion} show that a discrete diffusion model can instead be trained by drawing samples from the reverse process itself, using an objective whose terms take the form
\begin{equation}
\mathcal{L}_{\mathrm{diff}}(\theta; \mathcal{G}) =
-\sum_{t=1}^{T} \mathbb{E}_{X_{T:t}}\big[S\big(q_\theta(X_{t-1} \mid X_t)\big)\big]
\;-\; \sum_{t=1}^{T} \mathbb{E}_{X_{T:t-1}}\big[\log p(X_t \mid X_{t-1})\big],
\label{eq:diffterms}
\end{equation}
where $S$ denotes Shannon entropy. Both expectations are over trajectories of the reverse process, and we approximate them by drawing $M$ trajectories from $q_\theta(X_{0:T} \mid \mathcal{G})$ for each instance. The first term prevents trajectory collapse during denoising, and the second term enforces consistency with the forward noise process of Eq.~\eqref{eq:bernoulli}. \citet{sanokowski2024_diffusion} pair Eq.~\eqref{eq:diffterms} with the expected energy of a Boltzmann distribution, minimizing a reverse KL divergence to a fixed target defined by a hand-specified energy function, which enables sampling of discrete solutions when ground-truth labels are unavailable. This framework could be applied to TSP, for which an energy function exists~\citep{Lucas_2014}, but doing so would substitute one hand-designed objective for another. Objectives of this kind are not competitive on TSP at scale: the unsupervised baseline UTSP crafts a similar TSP-specific surrogate loss, yet is outperformed by simple heuristic heatmaps~\citep{softdist2024, pan2026beyondheatmap}. Supervision appears to close the gap, so we keep the supervision but replace only its source, supplying the task signal as a cross-entropy against soft targets built from MCTS ensembles.

\paragraph{Self-supervised training objective.}
The heatmap is compared against the target matrix of Eq.~\eqref{eq:target} by a soft-target binary cross-entropy. Let $p^{(t,b)}_{ik}$ denote the model's probability for candidate edge $k$ of node $i$ at denoising step $t$ on instance $\mathcal{G}_b$, and $Y^{(b)}$ the target cached for that instance. The self-supervised loss on a single instance is
\begin{equation}
\mathcal{L}_{\mathrm{SSL}}(\theta; \mathcal{G}_b) = \frac{1}{T\,N}
\sum_{t=1}^{T} \sum_{i=1}^{N} \sum_{k=1}^{K}
\Big[ -\,Y^{(b)}_{ik}\log p^{(t,b)}_{ik}
      \;-\; \big(1-Y^{(b)}_{ik}\big)\log\big(1-p^{(t,b)}_{ik}\big) \Big],
\label{eq:ssl}
\end{equation}
which supervises the heatmap at every step of the denoising trajectory. Combining this loss with the diffusion terms keeps the reverse process a well-formed diffusion model, while $\mathcal{L}_{\text{SSL}}$ drives solution quality. Averaging over a batch of $B$ instances drawn from a training distribution $\omega(\mathcal{G})$, the full objective is
\begin{equation}
\mathcal{L}(\theta) = \frac{1}{B}\sum_{b=1}^{B}
\Big[\mathcal{T}\,\mathcal{L}_{\mathrm{diff}}(\theta; \mathcal{G}_b)
+ \lambda\,\mathcal{L}_{\mathrm{SSL}}(\theta; \mathcal{G}_b)\Big],
\label{eq:objective}
\end{equation}
where $\lambda$ controls the weight of self-supervision. The temperature $\mathcal{T}$ scales the diffusion terms and is annealed from $\mathcal{T}_{\max}$ to $0$ over training. Early on, a high temperature keeps each denoising distribution high-entropy, preventing the model from committing to edge rankings while the targets are still uninformative, which is precisely when they are computed from a near-random heatmap. As $\mathcal{T}$ decreases, the regularizer fades, and the self-supervised term increasingly determines the heatmap.

\providecolor{revblue}{RGB}{0,40,160}%
\providecommand{\rev}[1]{{\color{revblue}#1}}
\section{Experiments}

\subsection{Experimental Settings}\label{sec:settings}
 
\textbf{Datasets and baselines.} We evaluate on the TSP-500, TSP-1000, and TSP-10000 test sets of \citet{Fu_2021}, which comprise $128$ instances at the first two scales and $16$ at the third, with node coordinates drawn uniformly from $[0,1]^2$. We compute reference objectives $L(\pi^{\ast})$ using Concorde~\citep{concorde} for TSP-500 and TSP-1000 and using LKH-3~\citep{lkh} for TSP-10000. The optimality gap of a tour $\pi$ is defined as $100 \cdot (L(\pi)/L(\pi^{\ast}) - 1)$. We compare against the exact solver Concorde and the heuristic solver LKH-3, both labeled \textbf{OR}, and the heatmap-guided MCTS methods Att-GCN~\citep{Fu_2021}, DIFUSCO~\citep{sun_difusco} and Fast-T2T~\citep{fastt2t}, all supervised on solver-generated tours (\textbf{SL}); GT-Prior~\citep{pan2026beyondheatmap} and SoftDist~\citep{softdist2024}, which are data-driven heuristics with no neural network (\textbf{DD}); DIMES~\citep{qiu2022dimes}, trained by reinforcement learning (\textbf{RL}); and UTSP~\citep{min2023_unsupervised}, trained by unsupervised learning (\textbf{UL}). \ours{} is self-supervised on MCTS-generated targets (\textbf{SSL}). We also include a non-informative \textsc{Zero} heatmap, which sets $\Phi_{ij} = 0$ for every edge. Baseline tour lengths and optimality gaps are reproduced from \citet{pan2026beyondheatmap}, Table~1, whose per-method tuned MCTS configurations we also adopt unchanged rather than retuning. The heatmaps used for the rank-based analysis of Table~\ref{tab:heatmap-quality} are the publicly released heatmaps of \citet{softdist2024}, which cover every method except Fast-T2T. All runtimes are measured on our hardware with the exception of Fast-T2T, as noted in Appendix~\ref{app:baselines}.
 
\textbf{MCTS decoding.} All heatmap methods are decoded with the MCTS implementation of \citet{Fu_2021}, using the per-method configurations tuned by \citet{pan2026beyondheatmap}. The search budget is $\tau= 50, 100, 1000$ seconds for TSP-500, TSP-1000, and TSP-10000, respectively. Each method receives the same MCTS budget, so differences in total runtime come from heatmap generation.

\begin{table}[htb]
\centering
\caption{\textbf{Results on large-scale TSP.} Baseline tour lengths and gaps are from
\citet{pan2026beyondheatmap}, Table~1; all runtimes are measured on our hardware. Methods with two
\textsc{Time} terms report heatmap generation and MCTS decoding, respectively. $^{\dagger}$ marks
the reference objective at each scale, against which all gaps are measured. \rev{\textsc{LKH-3 (time-matched)}
runs with a wall-clock limit equal to \ours{}'s total time (heatmap generation plus MCTS), with one thread
per instance; a negative gap is a tour shorter than the reference.} \best{Bold} marks the
best gap \rev{among heatmap-guided methods} at each scale and \snd{underline} the second best. Test sets, reference objectives, search
budgets and the \textsc{Type} legend are given in Section~\ref{sec:settings}.
$^{\ast}$Fast-T2T heatmap times are quoted rather than measured; see Appendix~\ref{app:baselines}.}
\label{tab:main}
\vspace{2mm}
\setlength{\tabcolsep}{5pt}
\renewcommand{\arraystretch}{1.0}
\footnotesize
\begin{adjustbox}{max width=\textwidth}
\begin{tabular}{@{\hspace{6pt}}ll|rrr|rrr|rrr@{\hspace{6pt}}}
\toprule
\multirow{2}{*}{\textsc{Method}} & \multirow{2}{*}{\textsc{Type}} &
\multicolumn{3}{c|}{\textsc{TSP-500}} & \multicolumn{3}{c|}{\textsc{TSP-1000}} &
\multicolumn{3}{c}{\textsc{TSP-10000}} \\
 & & \textsc{Length} \dna & \textsc{Gap} \dna & \textsc{Time} \dna
   & \textsc{Length} \dna & \textsc{Gap} \dna & \textsc{Time} \dna
   & \textsc{Length} \dna & \textsc{Gap} \dna & \textsc{Time} \dna \\
\midrule
\textsc{Concorde} & \textsc{OR(exact)} & 16.55$^{\dagger}$ & --- & 2.11m & 23.12$^{\dagger}$ & --- & 44.20m & --- & --- & --- \\
\textsc{LKH-3 (default)} & \textsc{OR(heuristic)} & 16.55 & 0.00\% & 3.74m & 23.12 & 0.00\% & 7.50m & 71.77$^{\dagger}$ & --- & 97.78m \\
\rev{\textsc{LKH-3 (time-matched)}} & \rev{\textsc{OR(heuristic)}} & \rev{16.55} & \rev{$-$0.02\%} & \rev{3.17m} & \rev{23.12} & \rev{$-$0.01\%} & \rev{6.33m} & \rev{71.78} & \rev{0.01\%} & \rev{20.25m} \\
\midrule
\textsc{Zero} & MCTS & 16.66 & 0.66\% & \tm{0.00m}{2.96m} & 23.39 & 1.16\% & \tm{0.00m}{5.93m} & 74.50 & 3.80\% & \tm{0.00m}{16.65m} \\
\textsc{SoftDist} & DD+MCTS & 16.62 & 0.43\% & \tm{0.00m}{2.96m} & 23.30 & 0.80\% & \tm{0.00m}{5.93m} & 73.89 & 2.95\% & \tm{0.00m}{16.65m} \\
\textsc{GT-Prior} & DD+MCTS & 16.63 & 0.50\% & \tm{0.00m}{2.96m} & 23.31 & 0.85\% & \tm{0.00m}{5.93m} & 73.31 & \snd{2.14\%} & \tm{0.00m}{16.65m} \\
\textsc{DIMES} & RL+MCTS & 16.66 & 0.43\% & \tm{0.18m}{2.96m} & 23.37 & 1.11\% & \tm{0.29m}{5.93m} & 73.97 & 3.06\% & \tm{1.67m}{16.65m} \\
\textsc{UTSP} & UL+MCTS & 16.69 & 0.90\% & \tm{0.12m}{2.96m} & 23.47 & 1.53\% & \tm{0.19m}{5.93m} & --- & --- & --- \\
\textsc{Att-GCN} & SL+MCTS & 16.66 & 0.69\% & \tm{1.03m}{2.96m} & 23.37 & 1.09\% & \tm{1.94m}{5.93m} & 73.95 & 3.03\% & \tm{5.62m}{16.65m} \\
\textsc{DIFUSCO} & SL+MCTS & 16.60 & 0.33\% & \tm{2.62m}{2.96m} & 23.24 & \snd{0.53\%} & \tm{10.20m}{5.93m} & 73.47 & 2.37\% & \tm{13.51m}{16.65m} \\
\textsc{Fast-T2T}$^{\ast}$ & SL+MCTS & 16.57 & \best{0.12\%} & \tm{0.50m}{2.96m} & 23.27 & 0.65\% & \tm{1.78m}{5.93m} & 74.80 & 4.22\% & \tm{7.73m}{16.65m} \\
\ours{} (ours) & SSL+MCTS & 16.59 & \snd{0.22\%} & \tm{0.21m}{2.96m} & 23.24 & \best{0.51\%} & \tm{0.40m}{5.93m} & 72.56 & \best{1.10\%} & \tm{3.60m}{16.65m} \\
\bottomrule
\end{tabular}
\end{adjustbox}
\end{table}
\textbf{Training and hardware.} We set $\tau_{\mathrm{train}} = 2.5, 5, 20$ seconds for TSP-500, TSP-1000, and TSP-10000, respectively. Model checkpoints are selected by the mean length of the initial tour that MCTS constructs from the heatmap on a held-out validation set, before any $k$-opt search. MESCO uses an AGNN as the denoising architecture, similar to DIFUSCO~\citep{sun_difusco}; Appendix~\ref{app:architecture} describes the neural network architecture in more detail, and Appendix~\ref{app:hyperparams} lists model hyperparameters and tuned MCTS hyperparameters for each scale. All experiments ran on a workstation with an Intel Core i9-10980XE CPU ($18$ cores, $36$ threads), $128$\,GiB of RAM and one NVIDIA RTX 3090 GPU. Heatmap generation runs on the GPU; MCTS runs on the CPU and is parallelized across $36$ threads.

 \begin{table}[tbp]
\centering
\caption{\textbf{Rank-based heatmap analysis.} For each node, we rank its outgoing edges by heatmap score and report the recall of the optimal successor within the top-$k$ (R@$k$), computed before MCTS decoding. Values are percentages. SoftDist and GT-Prior rank edges monotonically in distance, so their recall reflects the cumulative $k$-nearest-neighbor prior rather than anything learned, and is identical for both at every scale. Omissions are explained in Appendix~\ref{app:baselines}.}
\label{tab:heatmap-quality}
\vspace{2mm}
\setlength{\tabcolsep}{5pt}
\renewcommand{\arraystretch}{1.0}
\footnotesize
\begin{adjustbox}{max width=0.85\textwidth}
\begin{tabular}{@{\hspace{6pt}}l|rrr|rrr|rrr@{\hspace{6pt}}}
\toprule
\multirow{2}{*}{\textsc{Method}} &
\multicolumn{3}{c|}{\textsc{TSP-500}} & \multicolumn{3}{c|}{\textsc{TSP-1000}} &
\multicolumn{3}{c}{\textsc{TSP-10000}} \\
 & R@1 \upa & R@2 \upa & R@5 \upa & R@1 \upa & R@2 \upa & R@5 \upa
   & R@1 \upa & R@2 \upa & R@5 \upa \\
\midrule
\textsc{SoftDist} & 44.02 & 69.56 & 94.25 & 43.76 & 69.36 & 94.46 & 44.59 & 70.46 & 94.86 \\
\textsc{GT-Prior} & 44.02 & 69.56 & 94.25 & 43.76 & 69.36 & 94.46 & 44.59 & 70.46 & 94.86 \\
\textsc{DIMES}    & 41.34 & 62.38 & 84.76 & 40.26 & 60.34 & 82.84 & 41.95 & 63.78 & 87.55 \\
\textsc{UTSP}     & 40.76 & 64.75 & 93.32 & 38.25 & 61.02 & 90.43 & --- & --- & --- \\
\textsc{Att-GCN}  & 44.00 & 74.43 & 94.45 & 43.56 & 73.47 & 94.08 & 43.05 & 73.17 & 92.81 \\
\textsc{DIFUSCO}  & \snd{46.42} & \snd{83.50} & \snd{96.82} & \snd{45.12} & \snd{81.62} & \snd{96.66} & \snd{46.36} & \snd{81.21} & \snd{96.64} \\
\ours{} (ours)    & \best{47.51} & \best{84.56} & \best{99.19} & \best{47.76} & \best{85.58} & \best{99.37} & \best{47.39} & \best{84.75} & \best{99.22} \\
\bottomrule
\end{tabular}
\end{adjustbox}
\end{table}

\subsection{Results on Large-Scale TSP}\label{sec:mainresults}

Table~\ref{tab:main} reports optimality gaps and runtimes for \ours{} and the heatmap-guided MCTS baselines. On TSP-500, \ours{} is competitive with the state-of-the-art supervised heatmap methods, splitting DIFUSCO and Fast-T2T. \ours outperforms DIFUSCO, which is trained on high-quality LKH-3 solutions, while generating heatmaps an order of magnitude faster on the same hardware. On TSP-1000, the gaps of supervised methods widen, while \ours{} degrades only slightly: \ours attains the best gap of any heatmap-guided MCTS method at this scale, at an inference cost comparable to label-free methods. The largest difference appears on TSP-10000, where \ours attains a $1.10\%$ gap, using only $3.60$ minutes of heatmap generation, while the second-best method, GT-Prior, is at $2.14\%$. DIFUSCO and Fast-T2T continue to degrade, reaching gaps comparable to the data-driven priors. Existing supervised heatmap methods therefore lose the advantage that they have at smaller problem sizes once LKH-3 labels become more difficult to obtain at scale, while \ours{} does not. \rev{Given the same total time as \ours{}, LKH-3 reaches the reference at every scale (Table~\ref{tab:main}, time-matched row); \ours{}'s contribution is the strongest heatmap generator within the heatmap-guided MCTS paradigm at the largest problem sizes (TSP-1000 and TSP-10000).}

Table~\ref{tab:heatmap-quality} examines heatmap quality directly. We sort each node's outgoing edges by predicted probability and report the recall of the optimal successor edge within the top-$k$, aggregated over all nodes and instances. Higher recall within a smaller candidate set indicates a better-focused search space for MCTS at test time. \ours{} attains the highest R@$k$ at every scale and every $k$, exceeding $99\%$ at R@5 throughout. DIFUSCO's recall declines with scale, most visibly at R@2, while \ours{} holds steady, which is reflected by the gaps in Table~\ref{tab:main}.

\begin{table}[t]
\centering\color{revblue}
\caption{\textbf{Zero-shot transfer to non-uniform instances.} Models trained on uniform instances are evaluated with checkpoints, MCTS configurations and budgets unchanged on clustered (\textsc{Clu}), explosion (\textsc{Exp}) and implosion (\textsc{Imp}) instances generated with the INViT generator~\citep{invit} ($128$ instances at TSP-500 and TSP-1000, $16$ at TSP-10000). All methods are run under one protocol on the same instances. Gaps (\%) are against Concorde (TSP-500, TSP-1000) and LKH-3 (TSP-10000). \best{Bold} marks the best and \snd{underline} the second best in each column.}
\label{tab:ood}
\vspace{2mm}
\setlength{\tabcolsep}{5pt}
\renewcommand{\arraystretch}{1.0}
\footnotesize
\begin{adjustbox}{max width=0.85\textwidth}
\begin{tabular}{@{\hspace{6pt}}l|rrr|rrr|rrr@{\hspace{6pt}}}
\toprule
\multirow{2}{*}{\textsc{Method}} &
\multicolumn{3}{c|}{\textsc{TSP-500}} & \multicolumn{3}{c|}{\textsc{TSP-1000}} &
\multicolumn{3}{c}{\textsc{TSP-10000}} \\
 & \textsc{Clu} \dna & \textsc{Exp} \dna & \textsc{Imp} \dna & \textsc{Clu} \dna & \textsc{Exp} \dna & \textsc{Imp} \dna
   & \textsc{Clu} \dna & \textsc{Exp} \dna & \textsc{Imp} \dna \\
\midrule
\textsc{Zero}     & 0.95 & 0.76 & 0.88 & 1.70 & 1.72 & 1.75 & 3.73 & 4.19 & 5.18 \\
\textsc{SoftDist} & 1.10 & 0.60 & 0.65 & 1.98 & 1.44 & 1.07 & 3.51 & 4.11 & 4.48 \\
\textsc{GT-Prior} & \snd{0.64} & \snd{0.48} & \snd{0.64} & 0.98 & 0.86 & 1.08 & \snd{2.13} & \snd{2.38} & \snd{2.83} \\
\textsc{DIFUSCO}  & 0.91 & 0.59 & \snd{0.64} & \snd{0.81} & \snd{0.69} & \best{0.61} & 3.03 & 2.86 & 3.05 \\
\ours{} (ours)    & \best{0.29} & \best{0.20} & \best{0.26} & \best{0.66} & \best{0.55} & \snd{0.74} & \best{1.32} & \best{1.67} & \best{1.70} \\
\bottomrule
\end{tabular}
\end{adjustbox}
\end{table}

\begin{table}[t]
\centering\color{revblue}
\caption{\textbf{Zero-shot transfer to TSPLIB.} Mean gap (\%) to the optimal tour over the Medium ($21$ instances, $500$--$2000$ nodes) and Large ($14$ instances, more than $2000$ nodes) groups of \citet{pan2026beyondheatmap}, Appendix~G, with MCTS configurations tuned on uniform instances. Baselines are from \citet{pan2026beyondheatmap}, Table~9; per-instance results are in Appendix~\ref{app:tsplib}. \best{Bold} marks the best and \snd{underline} the second best.}
\label{tab:tsplib}
\vspace{2mm}
\setlength{\tabcolsep}{5pt}
\renewcommand{\arraystretch}{1.0}
\footnotesize
\begin{adjustbox}{max width=\textwidth}
\begin{tabular}{@{\hspace{6pt}}l|rrrrrrrr|r@{\hspace{6pt}}}
\toprule
\textsc{Group} & \textsc{Zero} & \textsc{Att-GCN} & \textsc{DIMES} & \textsc{UTSP} & \textsc{SoftDist} & \textsc{DIFUSCO} & \textsc{Fast-T2T} & \textsc{GT-Prior} & \ours{} \\
\midrule
Medium & 15.24 & 11.47 & 10.64 & 12.03 & 6.79 & \best{2.38} & 4.18 & 10.08 & \snd{2.70} \\
Large  & 5.54 & \snd{3.92} & 5.48 & 26.51 & 4.43 & 5.68 & 6.81 & \best{3.53} & 4.34 \\
\bottomrule
\end{tabular}
\end{adjustbox}
\end{table}

\rev{\subsection{Generalization to Out-of-Distribution Instances} Because \ours{}'s targets are built from the model's own heatmap, a natural concern is that it specializes to the training distribution (uniform TSP). Table~\ref{tab:ood} evaluates each method zero-shot on clustered, explosion and implosion instances, with checkpoints, MCTS configurations and budgets unchanged from the uniform setting. \ours{} attains the best gap in eight of the nine settings; on TSP-1000 implosion DIFUSCO is ahead ($0.61\%$ vs $0.74\%$). Its margin grows with scale: at TSP-10000 it is $0.8$--$1.1$ points ahead of GT-Prior, the strongest baseline on uniform instances, while DIFUSCO, the strongest supervised method on uniform TSP-10000, does not transfer as well ($2.9$--$3.1\%$). On TSPLIB (Table~\ref{tab:tsplib}), \ours{} is second of nine methods on the Medium group ($2.70\%$, best on $9$ of $21$ instances) and third on the Large group ($4.34\%$); per-instance results are in Appendix~\ref{app:tsplib}.}

\subsection{Cost of Supervision}\label{sec:cost}
Table~\ref{tab:labelcost} compares the cost of generating supervision for the supervised diffusion models against \ours. For each baseline, we calculate the CPU hours required to produce its training labels offline, using the published training-set sizes and our measured per-instance solver runtime, and compare this to the total MCTS \rev{CPU time} incurred by \ours{} building targets online. For TSP-500 and TSP-1000, the baselines spend \rev{$1{,}454$ and $1{,}584$} CPU-hours on labels alone, before any training begins. For TSP-10000, the cost reaches roughly \rev{$5{,}500$} CPU-hours for DIFUSCO's $6{,}400$-instance dataset, which \ours{} reduces by \rev{$109\times$. Per instance, \ours{}'s targets cost more than LKH-3 labels at TSP-500 and TSP-1000, where LKH-3 is fast, but $3.4\times$ less at TSP-10000, where solver runtime dominates.} The bottleneck also shapes what can be trained on: as problem size grows, supervised heatmap methods must shrink their training sets to keep labeling tractable. As a result, these models struggle to generalize at scale, especially on TSP-10000.

\begin{table}[t]
\centering\color{revblue}
\caption{\textbf{Cost of supervision.} CPU time measured on our hardware. LKH-3 labels (default settings) are timed per instance, and DIFUSCO's published training sets are costed at the same per-instance time. \textsc{Target cost} covers every target computation during training ($7$ / $5$ / $4$, the initial one plus each refresh). Training GPU-hours are on one RTX 3090 (DIFUSCO at TSP-10000: NVIDIA L40S).}
\label{tab:labelcost}
\vspace{2mm}
\setlength{\tabcolsep}{6pt}
\renewcommand{\arraystretch}{1.0}
\footnotesize
\begin{adjustbox}{max width=0.80\textwidth}
\begin{tabular}{@{\hspace{6pt}}l|rrr@{\hspace{6pt}}}
\toprule
 & \textsc{TSP-500} & \textsc{TSP-1000} & \textsc{TSP-10000} \\
\midrule
LKH-3 (default), CPU time per instance & 40.9\,s & 89.1\,s & 3{,}113\,s \\
\midrule
\multicolumn{4}{@{}l}{\textit{Supervised: DIFUSCO~\citep{sun_difusco}}} \\
\quad training instances in published dataset          & 128{,}000 & 64{,}000 & 6{,}400 \\
\quad label cost (CPU hours)       & 1{,}454 & 1{,}584 & 5{,}534 \\
\quad training (GPU hours)         & 190 & 283 & 265 \\
\midrule
\multicolumn{4}{@{}l}{\textit{Self-supervised: \ours{} (ours)}} \\
\quad training instances           & 4{,}000 & 2{,}000 & 200 \\
\quad target cost (CPU hours)      & 402.5 & 282.5 & \best{50.6} \\
\quad training (GPU hours)         & 5.4 & 3.4 & \best{4.5} \\
\midrule
LKH-3 labels for \ours{}'s instances (CPU hours) & 45.5 & 49.5 & 172.9 \\
\ours{} target cost $\div$ LKH-3 labels, same instances & 8.9$\times$ & 5.7$\times$ & \best{0.29$\times$} \\
\bottomrule
\end{tabular}
\end{adjustbox}
\end{table}

\begin{table}[t]
\centering\color{revblue}
\caption{\textbf{Ablation of the MCTS ensemble and entropy regularization at TSP-500.} Each variant differs from \ours{} in
exactly one respect, shares the rest of the training settings, and is decoded with its own tuned MCTS configuration.
\textsc{Refresh} indicates whether the targets are recomputed from the current model during training (\checkmark) or computed only once at the start of training. Gaps are the mean $\pm$ standard deviation over $5$ decoding seeds.}
\label{tab:ablation}
\vspace{2mm}
\setlength{\tabcolsep}{5pt}
\renewcommand{\arraystretch}{1.0}
\footnotesize
\begin{adjustbox}{max width=0.85\textwidth}
\begin{tabular}{@{\hspace{6pt}}l|cccc|cc|cc@{\hspace{6pt}}}
\toprule
\multirow{2}{*}{\textsc{Variant}} & \multirow{2}{*}{$R$} & \multirow{2}{*}{\textsc{Refresh}}
 & \multirow{2}{*}{\textsc{Target}} & \multirow{2}{*}{\textsc{Entropy Regularizer}}
 & \multicolumn{2}{c|}{\textsc{Tour}} & \multicolumn{2}{c}{\textsc{Heatmap}} \\
 & & & & & \textsc{Length} \dna & \textsc{Gap} \dna
   & R@1 \upa & R@5 \upa \\
\midrule
Best-of-$R$      & 20 & \checkmark & one-hot  & \checkmark & 16.593 & $0.260 \pm 0.008\%$ & 46.70 & 98.80 \\
$R = 5$          &  5 & \checkmark & weighted & \checkmark & 16.593 & $0.262 \pm 0.008\%$ & 47.20 & 98.80 \\
$R = 1$          &  1 & \checkmark & one-hot  & \checkmark & 16.594 & $0.267 \pm 0.023\%$ & 46.80 & 98.70 \\
Single refresh   & 20 &            & weighted & \checkmark & 16.630 & $0.483 \pm 0.010\%$ & 45.40 & 98.30 \\
No entropy term  & 20 & \checkmark & weighted &            & 16.598 & $0.291 \pm 0.012\%$ & 47.08 & 98.79 \\
\midrule
\ours{}          & 20 & \checkmark & weighted & \checkmark & \best{16.588} & \best{\boldmath$0.230 \pm 0.015\%$} & \best{47.51} & \best{99.19} \\
\bottomrule
\end{tabular}
\end{adjustbox}
\end{table}

\subsection{Ablation Analysis}\label{sec:ablation}

Table~\ref{tab:ablation} measures how the ensemble design affects performance on TSP-500 against \rev{five} variants, each differing from \ours{} in one respect\rev{, over $5$ decoding seeds}. \emph{Best-of-$R$} replaces the quality-weighted vote with a one-hot target from the shortest tour found; \emph{$R=5$} and \emph{$R=1$} reduce the ensemble size at a matched search budget; \emph{single refresh} \rev{computes the targets only once, at the start of training, and never recomputes them}\rev{; and \emph{no entropy term} removes the entropy regularizer}. All \rev{five} underperform \ours{}, but not equally. Reducing the ensemble or collapsing it to a single tour costs \rev{$0.03$ to $0.04$} points of gap, \rev{consistently across seeds}, so aggregation contributes beyond what any one rollout provides. The refresh loop matters far more: freezing the targets more than doubles the gap to \rev{$0.48\%$}, which is the only variant that DIFUSCO outperforms at this scale. Its heatmap is also the most diffuse of the \rev{variants}, which is what a model trained on targets from a near-random prior would be expected to produce. Removing the entropy regularizer costs \rev{$0.06$} points, consistent with its role in maintaining exploration early in training.

\section{Conclusion}
We introduced \ours, a self-supervised diffusion framework that learns TSP heatmaps from MCTS ensembles. Placing MCTS inside the training loop aligns the training signal with the search used at test time, transfers zero-shot beyond uniform instances, and, at the scales where solver labels become expensive, builds supervision at a fraction of their cost. Aggregating rollouts run under many search configurations recovers optimal edges that no single rollout contains; the same variance suggests that learning per-instance search configurations may further help at test time. The framework requires only a heatmap-guided stochastic search that returns decomposable solutions, so it should extend to other pipelines; Appendix~\ref{app:cvrp} gives preliminary evidence on CVRP.

\subsection*{AI use statement}

In this work, we used generative AI tools to assist with the presentation of the paper, including revising the manuscript, formatting tables, and improving readability, as well as for summarizing related work and writing and editing software code. All AI-assisted code edits were checked for correctness, and all summaries of prior work were verified against the original papers. The core method, experimental design, and results were not generated by AI tools. We take responsibility for the final content of this work, including any text, claims, or artifacts produced with AI assistance.

\subsection*{Ethics statement}

We believe this work does not violate the ICLR Code of Ethics.

\subsection*{Reproducibility statement}

Code, checkpoints, and heatmaps are available at \codelink. We include scripts for training models, generating heatmaps from model checkpoints, and decoding those heatmaps with MCTS. A detailed README offers step-by-step instructions for setting up the environment and dependencies needed to reproduce the results in the paper. We additionally release the trained checkpoints for all three problem scales, together with the heatmaps they produce on the test sets, so that the reported optimality gaps can be reproduced by decoding the released heatmaps directly, without retraining. Checkpoints for the ablation variants of Section~\ref{sec:ablation} are included on the same terms.
 
The experimental setup, including datasets, reference solvers, decoding budgets and hardware, is described in Section~\ref{sec:settings}. Full training hyperparameters for each problem scale are given in Appendix~\ref{app:hyperparams}, alongside the MCTS configuration space sampled during target construction, the grid over which the decoder is tuned at evaluation, and the tuned configurations used to produce our reported results. The target construction procedure is specified in Section~\ref{method:ssl} and given as pseudocode in Appendix~\ref{app:alg}. All training runs use a fixed random seed, reported with the configurations.
 
Test instances are taken from the established benchmarks of \citet{Fu_2021}; training instances are generated from the same uniform distribution and the generation code is included. Baseline tour lengths and optimality gaps are reproduced from \citet{pan2026beyondheatmap}, whose tuned MCTS configurations we adopt unchanged. Unless stated otherwise, reported inference times for baselines are taken from our own hardware for fairness.

\bibliography{bibliography}
\bibliographystyle{iclr2027_conference}

\appendix
\providecolor{revblue}{RGB}{0,40,160}%
\providecommand{\rev}[1]{{\color{revblue}#1}}
\newpage
\raggedbottom %
\renewcommand{\topfraction}{0.9}
\renewcommand{\bottomfraction}{0.8}
\renewcommand{\textfraction}{0.1}
\renewcommand{\floatpagefraction}{0.75}
\makeatletter
\setlength{\@fptop}{0pt}            %
\setlength{\@fpbot}{0pt plus 1fil}  %
\makeatother
\section{Appendix}

\subsection{Extended Related Work}\label{appendix:relatedwork}
 
Neural approaches to TSP are conventionally grouped by how a solution is produced. \emph{Construction methods} build a tour incrementally, adding one node at a time until the route is complete. \emph{Improvement methods} begin from a complete tour and apply local operators repeatedly until a computational budget is exhausted. The heatmap-guided MCTS paradigm studied in this paper draws on both, using a network to score every edge in a single pass and an improvement-based search to construct and refine a tour from those scores.
 
\paragraph{Construction methods.} \citet{vinyals_pointer_2015} introduced the Pointer Network, which decodes a tour autoregressively with a recurrent architecture trained on pre-computed solutions. \citet{bello_2017} replaced that supervision with reinforcement learning, using the negative tour length as a reward. Transformer architectures~\citep{vaswani} subsequently displaced the recurrent decoder~\citep{kool_attention_2018, kwon_pomo_2020, kim_sym-nco}, with further work on training procedures~\citep{bi_knowledge} and decoding strategies~\citep{choo2022simulation}. These methods are effective up to roughly 100 nodes but scale poorly beyond it~\citep{joshi2022, Fu_2021}, since the action space grows linearly in $N$ while self-attention costs $O(N^2)$ per step. One response is to decompose the problem: \citet{pan_h-tsp_2023} solve large instances hierarchically as a set of smaller open-loop sub-problems, which reduces training cost at a substantial price in solution quality, reporting gaps of $6.62\%$ at TSP-1000 and $7.32\%$ at TSP-10000.
 
\paragraph{Improvement methods.} Improvement-based solvers learn to guide classical local operators
rather than to construct tours. Representative operators include learned local search~\citep{chen_learning_2019, Lu2020}, ruin-and-repair~\citep{hottung_neural_2020}, and 2-opt~\citep{dacosta2020, wu_learning_2020, ma_learning_2021}. Their principal difficulty at scale is sparse reward: on large graphs, most local moves leave the objective essentially unchanged, so the learning signal is weak~\citep{joshi2022}. \citet{2024glop} address this by decomposing instances and improving the sub-problems, again trading solution quality for tractability.
 
\paragraph{Heatmap-guided search.} The paradigm we work in combines non-autoregressive heatmap generation with an improvement-based search. A network scores every edge in a single non-autoregressive pass~\citep{nowak2018, joshi_efficient_2019, kool_deep_2021}, and a search consumes those scores as a prior. The scoring model may be trained by supervised learning~\citep{Fu_2021, sun_difusco, fastt2t}, by reinforcement learning~\citep{qiu2022dimes}, or by an unsupervised surrogate loss~\citep{min2023_unsupervised}. The decoder varies as well: MCTS is standard for TSP at scale~\citep{Fu_2021}, but beam search~\citep{joshi_efficient_2019}, dynamic programming~\citep{kool_deep_2021}, ant colony optimization~\citep{ye2023deepaco, gfacs}, and guided tree search~\citep{li2018} have all been paired with learned priors, the last of these for maximum independent set rather than routing. All of these approaches ultimately supply a learned prior over solution components and the search, not the network, produces the solution.
 
\paragraph{Search in the training loop.} Search has also been used inside the training loop, though to different ends than ours. DeepACO~\citep{ye2023deepaco} and GFACS~\citep{gfacs} apply local search to sampled solutions and train on the refined trajectories, with GFACS additionally reshaping the energy of each sample using the energy of its locally-searched refinement. In both cases the search improves individual training samples, and the learning signal remains the objective value of those samples. We instead aggregate across many independent searches on the same instance and distill their agreement into a per-node target, so that the signal is the collective behavior of an ensemble rather than the quality of any one solution.

\subsection{MCTS Target Refresh Algorithm}\label{app:alg}
 
Algorithm~\ref{alg:mcts-refresh} gives the MCTS target refresh procedure in full. Each rollout casts one hard successor vote per node, and the target is their quality-weighted average, a distribution over the $K$ candidates rather than a single tour. The refresh is invoked every $P$ epochs; between refreshes the targets are fixed and the self-supervised term of Eq.~\eqref{eq:ssl} reduces to a binary cross-entropy against them, alongside the diffusion loss of Eq.~\eqref{eq:diffterms}. The forward pass at line~2 is taken without gradients, and the symmetrization at line~3 reflects that MCTS operates on an undirected edge weighting.
 
\begin{algorithm}[H]
\DontPrintSemicolon
\SetAlgoLined
\small
\caption{MCTS target refresh}
\label{alg:mcts-refresh}
\KwIn{dataset $\mathcal{D}$, parameters $\theta$, rollouts $R$, budget $\tau$, configuration space
      $\mathcal{C}$, quality temperature $T_q$}
\KwOut{target matrix $Y^{(b)} \in [0,1]^{N \times K}$ for every $\mathcal{G}_b \in \mathcal{D}$}
\ForEach{$\mathcal{G}_b \in \mathcal{D}$}{
  $\Phi \gets f_\theta(\mathcal{G}_b)$;\quad
  $\Phi^{\mathrm{sym}} \gets \tfrac{1}{2}(\Phi + \Phi^{\top})$\;
  \For{$r = 1, \dots, R$}{
    $c_r \sim \mathrm{Uniform}(\mathcal{C})$;\quad
    $\pi_r \gets \textsc{MctsSolve}(\Phi^{\mathrm{sym}}, \tau; c_r)$;\quad
    $\ell_r \gets L(\pi_r)$\;
    $v^{(r)}_{ik} \gets \mathbf{1}\big[\mathrm{nn}_k(i) = \pi_r(i)\big]$ \tcp*{hard vote}
  }
  $\ell_{\min} \gets \min_{1 \le j \le R} \ell_j$\;
  $w_r \gets \mathrm{softmax}_r\big(-(\ell_r - \ell_{\min})/(T_q\,\ell_{\min})\big)$\;
  $Y^{(b)} \gets \sum_{r=1}^{R} w_r\, v^{(r)}$\;
}
\Return $\{Y^{(b)}\}$\;
\end{algorithm}

\subsection{Denoising Architecture}\label{app:architecture}
 
Following DIFUSCO~\citep{sun_difusco} and Fast-T2T~\citep{fastt2t}, we adopt an anisotropic graph neural network as the denoising model. Each layer updates edge embeddings from the embeddings of their incident nodes together with sinusoidal features of the current timestep $t$, and node embeddings are then updated through gated message passing that makes aggregation edge-aware. The
inputs at timestep $t$ are sinusoidal features of the two-dimensional node coordinates, the discrete edge matrix $X_{t+1}$ from the previous denoising step, and the sinusoidal embedding of $t$. Layer counts, hidden dimensions, and the remaining architectural settings are listed for each problem scale in Table~\ref{tab:hyperparams}.

\subsection{Hyperparameters}\label{app:hyperparams}
 
Table~\ref{tab:hyperparams} lists the settings used at each problem scale. Values common to all
scales are given once; the remainder vary with $N$ and are reported per scale. Refresh cost is
the dominant term at large $N$, so the number of instances and rollouts is reduced as $N$ grows
while the total number of supervised rows, $|\mathcal{D}| \times N$, is held roughly constant.
\rev{The TSP-500 model is trained from scratch; the TSP-1000 model is fine-tuned from the TSP-500 model, and the TSP-10000 model from the TSP-1000 model. Targets are computed at epoch $0$ and then recomputed from the current model every $P$ epochs; we refer to each recomputation as a \emph{refresh}. This gives $7$, $5$ and $4$ target computations at the three scales (the initial one plus $6$, $4$ and $3$ refreshes).}
 
\begin{table}[htbp]
\centering
\caption{Hyperparameters used at each problem scale.}
\label{tab:hyperparams}
\vspace{2mm}
\setlength{\tabcolsep}{6pt}
\renewcommand{\arraystretch}{1.0}
\footnotesize
\begin{adjustbox}{max width=\textwidth}
\begin{tabular}{@{\hspace{6pt}}ll|rrr@{\hspace{6pt}}}
\toprule
\textsc{Symbol} & \textsc{Meaning} & \textsc{TSP-500} & \textsc{TSP-1000} & \textsc{TSP-10000} \\
\midrule
\multicolumn{5}{@{}l}{\textit{Model and training}}\\
$K$            & $k$NN candidate set size          & 25 & 25 & 25 \\
$T$            & denoising steps                   & 3 & 3 & 3 \\
$M$            & reverse-process samples per graph & 2 & 2 & 1 \\
--             & AGNN layers                       & 8 & 8 & 8 \\
--             & hidden dimension                  & 64 & 64 & 64 \\
$B$            & batch size (graphs)               & 8 & 4 & 1 \\
$\eta$         & learning rate                     & $2\times10^{-3}$ & $1\times10^{-3}$ & $1\times10^{-3}$ \\
$\mathcal{T}_{\max}$ & initial annealing temperature & 0.1 & 0.001 & 0.001 \\
--             & annealing epochs                  & 250 & 150 & 100 \\
$\lambda$      & self-supervision coefficient      & 200 & 200 & 200 \\
\midrule
\multicolumn{5}{@{}l}{\textit{MCTS target construction}}\\
$|\mathcal{D}|$ & training graphs                  & 4000 & 2000 & 200 \\
$R$            & rollouts per graph                & 20 & 20 & 10 \\
$\tau$         & MCTS budget per rollout (s)       & 2.5 & 5 & 20 \\
$P$            & refresh interval (epochs)         & 40 & 30 & 25 \\
$T_q$          & quality-weighting temperature     & 0.05 & 0.05 & 0.05 \\
\bottomrule
\end{tabular}
\end{adjustbox}
\end{table}
 
\textbf{Search configuration spaces.} Table~\ref{tab:configspaces} lists the MCTS configuration
space used at evaluation, following \citet{pan2026beyondheatmap}, alongside the space
$\mathcal{C}$ sampled at each rollout during target construction. The training space is
identical across problem scales and deliberately differs from the evaluation grid in \rev{three} respects.
We fix \texttt{Use\_Heatmap} $=$ \texttt{True} rather than sampling it, since a rollout that ignores
the heatmap builds its candidate sets from nearest-neighbor proximity alone and so reports nothing about the model's learned rankings, which is what the targets are meant to capture. We also exclude
$\alpha = 0$, which corresponds to pure exploitation of the current prior and therefore cannot surface edges that the prior does not already rank highly; excluding it measurably improves the recall of distant optimal edges in the resulting targets. \rev{Finally, \texttt{Max\_Candidate\_Num} is sampled from $\{5, 10, 25\}$, so that candidate sets stay within the $K = 25$ nearest neighbors over which targets are defined.} Both \rev{$\alpha$ and \texttt{Use\_Heatmap}} remain part of the evaluation grid, where the tuner is free to select them.
 
\begin{table}[htbp]
\centering
\caption{MCTS configuration spaces. The evaluation grid is tuned per method and per scale by
grid search~\citep{pan2026beyondheatmap}; the training space is sampled uniformly and
independently for each of the $R$ rollouts used to construct a target.}
\label{tab:configspaces}
\vspace{2mm}
\setlength{\tabcolsep}{6pt}
\renewcommand{\arraystretch}{1.0}
\footnotesize
\begin{adjustbox}{max width=\textwidth}
\begin{tabular}{@{\hspace{6pt}}l|ll@{\hspace{6pt}}}
\toprule
\textsc{Parameter} & \textsc{Evaluation grid} & \textsc{Training space} $\mathcal{C}$ \\
\midrule
\texttt{Alpha}              & $\{0, 1, 2\}$              & $\{1, 2\}$ \\
\texttt{Beta}               & $\{10, 100, 150\}$         & $\{10, 100, 150\}$ \\
\texttt{Max\_Depth}         & $\{10, 50, 100, 200\}$     & $\{10, 50, 100, 200\}$ \\
\texttt{Max\_Candidate\_Num}& $\{5, 20, 50, 1000\}$      & \rev{$\{5, 10, 25\}$} \\ %
\texttt{Param\_H}           & $\{2, 5, 10\}$             & $\{2, 5, 10\}$ \\
\texttt{Use\_Heatmap}       & $\{\texttt{True}, \texttt{False}\}$ & $\{\texttt{True}\}$ \\
\midrule
$\tau$ (s) & \makecell[l]{$50$ (TSP-500), $100$ (TSP-1000),\\ $1000$ (TSP-10000)}
           & \makecell[l]{$2.5$ (TSP-500), $5$ (TSP-1000),\\ $20$ (TSP-10000)} \\
\bottomrule
\end{tabular}
\end{adjustbox}
\end{table}
 
\textbf{Tuned search configuration for \ours{}.} We tune the decoding hyperparameters of
\ours{} with the same grid search and the same tuning set used for the baselines, so that no
method receives an advantage from its search configuration. The selected settings are given in
Table~\ref{tab:ourconfig}.
 
\begin{table}[htbp]
\centering
\caption{MCTS configuration selected for \ours{} at each scale, obtained by grid search over
the evaluation grid of Table~\ref{tab:configspaces}. Baseline configurations are those published
by \citet{pan2026beyondheatmap}.}
\label{tab:ourconfig}
\vspace{2mm}
\setlength{\tabcolsep}{6pt}
\renewcommand{\arraystretch}{1.0}
\footnotesize
\begin{adjustbox}{max width=\textwidth}
\begin{tabular}{@{\hspace{6pt}}l|rrrrrc@{\hspace{6pt}}}
\toprule
\textsc{Scale} & \texttt{Alpha} & \texttt{Beta} & \texttt{Max\_Depth}
 & \texttt{Max\_Candidate\_Num} & \texttt{Param\_H} & \texttt{Use\_Heatmap} \\
\midrule
TSP-500   & 0 & 150 & 200 &  5 & 2 & \texttt{True} \\
TSP-1000  & 0 &  10 & 200 & 50 & 5 & \texttt{True} \\
TSP-10000 & 2 &  10 & 200 & 20 & 2 & \texttt{True} \\
\bottomrule
\end{tabular}
\end{adjustbox}
\end{table}

\subsection{Baseline Details}\label{app:baselines}

Baseline tour lengths and optimality gaps are reproduced from \citet{pan2026beyondheatmap},
Table~1, whose per-method tuned MCTS configurations we adopt unchanged rather than retuning.
Concorde, LKH-3 and every baseline heatmap generator were rerun on our own hardware, with the
exception noted below. For the rank-based analysis of Table~\ref{tab:heatmap-quality} we use the
publicly released heatmaps of \citet{softdist2024}.
 
\textbf{Fast-T2T.} Its heatmap generation times in Table~\ref{tab:main} are quoted from
\citet{pan2026beyondheatmap} rather than measured. The released checkpoints correspond to several
model variants and the paper does not specify which produced the cited results, so the matching
configuration cannot be reproduced. Those timings were obtained on different hardware and are not
directly comparable to the remaining rows. For the same reason, \citet{softdist2024} release no
heatmaps for Fast-T2T and it is omitted from Table~\ref{tab:heatmap-quality}.
 
\textbf{UTSP.} No model checkpoint is released at TSP-10000, so UTSP appears only at TSP-500 and TSP-1000.

\subsection{MCTS Details}\label{app:mcts}

We use the improvement-based MCTS of \citet{Fu_2021} without modification. Given a heatmap $\Phi$, an edge weight matrix is initialized as $W_{ij} = 100 \cdot \Phi_{ij}$ and an access frequency matrix $Q$ is initialized to zero. At each step the search samples a set of $k$-opt moves according
to the potential
\begin{equation}
Z_{ij} = \frac{W_{ij}}{\Omega_i} + \alpha\sqrt{\frac{\ln(C+1)}{Q_{ij} + 1}},
\label{eq:potential}
\end{equation}
where $\alpha$ controls exploration, $\Omega_i = \sum_{j \neq i} W_{ij}$ normalizes the weights of node $i$, and $C$ is a move counter. When a sampled move yields a shorter tour $\pi'$ it is accepted and the weights of the participating edges are reinforced,
\begin{equation}
W_{ij} \leftarrow W_{ij} + \beta\bigg(\exp\bigg(\frac{L(\pi) - L(\pi')}{L(\pi)}\bigg) - 1\bigg),
\label{eq:reinforce}
\end{equation}
where $\beta$ controls the update magnitude. If no improving move is found the search restarts from a new initial tour biased by the updated weights, and continues until the time limit $\tau$ is reached.
 
The search exposes six tunable parameters: the exploration coefficient $\alpha$, the update coefficient $\beta$, the maximum $k$ for $k$-opt moves (\texttt{Max\_Depth}), the candidate edge set size per node (\texttt{Max\_Candidate\_Num}), the number of simulations per move (\texttt{Param\_H}), and whether the heatmap is used to construct the initial candidate sets (\texttt{Use\_Heatmap}). Table~\ref{tab:configspaces} lists the grid over which these are tuned at evaluation alongside the space we sample from during target construction.

\rev{\subsection{Variance Across Decoding Seeds}\label{app:seeds}}

{\color{revblue}
Given that MCTS is stochastic, we extend the results of Table~\ref{tab:main} by running MCTS across multiple random seeds and measuring the variance in the optimality gaps. Table~\ref{tab:seeds} reports the mean and standard deviation over $5$ decoding seeds for \ours{} and the two strongest baselines at TSP-10000, under the budgets and configurations of Table~\ref{tab:main}, together with the per-instance difference between \ours{} and each baseline. Seed-to-seed standard deviations are at most $0.03$ points at every scale, and \ours{} is ahead of GT-Prior on every instance at every scale.

\begin{table}[htbp]
\centering\color{revblue}
\caption{\textbf{Decoding-seed variance.} Gap (\%) as mean $\pm$ standard deviation over $5$ decoding seeds, and the paired per-instance difference to \ours{} (baseline gap minus \ours{} gap, in percentage points), with the share of instances on which \ours{} is ahead. Paired difference: per instance, the baseline’s gap minus MESCO’s gap under the same decoding seed, averaged over instances; mean ± sd over 5 seeds, in percentage points. In parentheses, the percentage of instances on which MESCO is ahead.}
\label{tab:seeds}
\vspace{2mm}
\setlength{\tabcolsep}{5pt}
\renewcommand{\arraystretch}{1.0}
\footnotesize
\begin{adjustbox}{max width=\textwidth}
\begin{tabular}{@{\hspace{6pt}}l|rrr|rrr@{\hspace{6pt}}}
\toprule
\multirow{2}{*}{\textsc{Method}} & \multicolumn{3}{c|}{\textsc{Gap (\%)}} & \multicolumn{3}{c}{\textsc{Paired difference to \ours{} (pp, \% instances)}} \\
 & \textsc{TSP-500} & \textsc{TSP-1000} & \textsc{TSP-10000} & \textsc{TSP-500} & \textsc{TSP-1000} & \textsc{TSP-10000} \\
\midrule
\textsc{GT-Prior} & $0.586 \pm 0.016$ & $0.907 \pm 0.021$ & $2.162 \pm 0.028$ & $0.357 \pm 0.012$ (100) & $0.357 \pm 0.015$ (100) & $1.062 \pm 0.042$ (100) \\
\textsc{DIFUSCO}  & $0.403 \pm 0.010$ & $0.580 \pm 0.008$ & $2.350 \pm 0.030$ & $0.173 \pm 0.022$ (82) & $0.030 \pm 0.013$ (51) & $1.249 \pm 0.041$ (100) \\
\ours{}           & \best{$0.230 \pm 0.015$} & \best{$0.550 \pm 0.010$} & \best{$1.100 \pm 0.025$} & --- & --- & --- \\
\bottomrule
\end{tabular}
\end{adjustbox}
\end{table}
}

\rev{\subsection{Equal Total Time and CPU-Only Inference}\label{app:equaltime}}

{\color{revblue}
Table~\ref{tab:main} gives every heatmap method the same MCTS budget, so methods that need no heatmap, such as GT-Prior and SoftDist, use less total time than \ours{}. Table~\ref{tab:equaltime} instead gives GT-Prior and SoftDist an MCTS budget equal to \ours{}'s total time in Table~\ref{tab:main}, that is, heatmap generation plus MCTS: $3.17$, $6.33$ and $20.25$\,min for the test sets at TSP-500, TSP-1000 and TSP-10000 ($0.107$, $0.107$ and $0.122$\,s per city), and compares them with \ours{} as reported in Table~\ref{tab:main}. Even with this additional search time, GT-Prior and SoftDist have $1.7$--$3.0\times$ the optimality gap of \ours{} at every problem size.

\begin{table}[htbp]
\centering\color{revblue}
\caption{\textbf{Equal total time.} Optimality gap (\%) of GT-Prior and SoftDist with an MCTS budget equal to \ours{}'s total time (heatmap generation plus MCTS; seed $1$), and of \ours{} as reported in Table~\ref{tab:main}. All three methods use the same total time per test set: $3.17$, $6.33$ and $20.25$\,min at TSP-500, TSP-1000 and TSP-10000.}
\label{tab:equaltime}
\vspace{2mm}
\setlength{\tabcolsep}{6pt}
\renewcommand{\arraystretch}{1.0}
\footnotesize
\begin{adjustbox}{max width=0.75\textwidth}
\begin{tabular}{@{\hspace{6pt}}l|rrr@{\hspace{6pt}}}
\toprule
\textsc{Method} & \textsc{TSP-500} & \textsc{TSP-1000} & \textsc{TSP-10000} \\
\midrule
\textsc{SoftDist} (MCTS only) & 0.60 & 0.94 & 3.25 \\
\textsc{GT-Prior} (MCTS only) & \snd{0.54} & \snd{0.89} & \snd{2.09} \\
\ours{} (heatmap + MCTS, Table~\ref{tab:main}) & \best{0.22} & \best{0.51} & \best{1.10} \\
\bottomrule
\end{tabular}
\end{adjustbox}
\end{table}

Heatmap generation for \ours{} also runs without a GPU. On the 36 CPU threads alone, generating heatmaps for the full test sets ($128$ / $128$ / $16$ instances) takes $18.4$ / $32.5$ / $159$\,s with three denoising steps and $7.0$ / $12.8$ / $133$\,s with one, against $1.3$ / $2.7$ / $122$\,s on the GPU. Per instance this is at most $9.9$\,s at TSP-10000, under $1\%$ of the $1000$\,s MCTS budget, so the comparison above is unchanged under CPU-only accounting.
}

\rev{\subsection{LKH-3 Under a Matched Time Budget}\label{app:lkhmatched}}

{\color{revblue}
The time-matched row of Table~\ref{tab:main} runs LKH-3 with default settings ($1$ run, $10{,}000$ trials) and a wall-clock limit equal to \ours{}'s total time ($3.17$ / $6.33$ / $20.25$\,min), one thread per instance as for MCTS. It reaches $-0.02\%$ / $-0.01\%$ / $+0.01\%$ against the reference objectives, within $0.006\%$ of the best tour found by any method on every instance. The same holds at the MCTS-only budgets of Table~\ref{tab:main} and at DIFUSCO's total time. These results place the heatmap-guided MCTS paradigm as a whole relative to a strong classical solver; within that paradigm, \ours{} is the strongest method on TSP-1000 and TSP-10000, the largest problem sizes.
}

\rev{\subsection{Single-Pass Network and Denoising Steps}\label{app:singlepass}}

{\color{revblue}
To separate the contribution of the training signal from that of the diffusion architecture, we freeze the MCTS-ensemble targets of the final \ours{} model at each scale and train two models on the identical targets: \ours{}'s three-step denoising model and a single-pass network with the same AGNN backbone trained with a cross-entropy to the targets. Table~\ref{tab:singlepass} reports both, together with the released \ours{} models at one and three denoising steps, all decoded with \ours{}'s configuration of Table~\ref{tab:ourconfig} over $5$ seeds. The single-pass model matches or improves on the three-step model at every scale, and recall is unchanged (R@5 $0.986$--$0.988$ at TSP-500, $0.981$--$0.982$ at TSP-1000). The training signal therefore carries \ours{}'s performance and transfers to a simpler, faster architecture.

\begin{table}[htbp]
\centering\color{revblue}
\caption{\textbf{Single-pass network and denoising steps.} Gap (\%) as mean $\pm$ standard deviation over $5$ decoding seeds.}
\label{tab:singlepass}
\vspace{2mm}
\setlength{\tabcolsep}{6pt}
\renewcommand{\arraystretch}{1.0}
\footnotesize
\begin{adjustbox}{max width=\textwidth}
\begin{tabular}{@{\hspace{6pt}}ll|rrr@{\hspace{6pt}}}
\toprule
\textsc{Model} & \textsc{Inference steps} & \textsc{TSP-500} & \textsc{TSP-1000} & \textsc{TSP-10000} \\
\midrule
\ours{} (released)            & 3 & $0.230 \pm 0.015$ & $0.550 \pm 0.010$ & $1.100 \pm 0.025$ \\
\ours{} (released)            & 1 & $0.221 \pm 0.005$ & $0.538 \pm 0.014$ & $1.103 \pm 0.014$ \\
\midrule
Frozen targets, three-step model & 3 & $0.212 \pm 0.010$ & $0.515 \pm 0.014$ & $1.111 \pm 0.024$ \\
Frozen targets, three-step model & 1 & $0.209 \pm 0.006$ & $0.517 \pm 0.010$ & $1.119 \pm 0.016$ \\
Frozen targets, single-pass      & 1 & \best{$0.187 \pm 0.010$} & \best{$0.502 \pm 0.007$} & \best{$1.067 \pm 0.007$} \\
\bottomrule
\end{tabular}
\end{adjustbox}
\end{table}
}

\rev{\subsection{Source of the Ensemble Targets}\label{app:targetsource}}

{\color{revblue}
\ours{} builds its targets with heatmap-guided MCTS. Table~\ref{tab:targetsource} compares three target sources at TSP-500 under identical training: (a) tours sampled from the heatmap and improved with 2-opt, (b) short LKH-3 runs with random seeds, which do not read the heatmap, and (c) MCTS as in \ours{}, each with $R = 20$ rollouts at the same per-rollout budget and frozen after a single computation. At TSP-500, LKH-3 returns near-optimal tours within the $2.5$\,s budget, so (b) amounts to near-optimal labels and is, by design, favourable to LKH-3; both (b) and (c) clearly improve on (a). This advantage does not carry to scale: at TSP-10000, LKH-3 with the same settings returns no tour within \ours{}'s $20$\,s per-rollout budget, since its candidate-set preprocessing alone takes about $107$\,s per instance.

\begin{table}[htbp]
\centering\color{revblue}
\caption{\textbf{Target source at TSP-500.} Frozen targets from three sources; gap (\%) as mean $\pm$ standard deviation over $5$ decoding seeds.}
\label{tab:targetsource}
\vspace{2mm}
\setlength{\tabcolsep}{6pt}
\renewcommand{\arraystretch}{1.0}
\footnotesize
\begin{adjustbox}{max width=0.75\textwidth}
\begin{tabular}{@{\hspace{6pt}}lc|rr@{\hspace{6pt}}}
\toprule
\textsc{Target source} & \textsc{Reads heatmap} & \textsc{3 steps} & \textsc{1 step} \\
\midrule
(a) Heatmap sampling + 2-opt & \checkmark & $0.256 \pm 0.004$ & $0.256 \pm 0.007$ \\
(b) LKH-3, random seeds      &            & $0.171 \pm 0.011$ & $0.170 \pm 0.008$ \\
(c) MCTS (\ours{})           & \checkmark & $0.196 \pm 0.009$ & $0.193 \pm 0.007$ \\
\bottomrule
\end{tabular}
\end{adjustbox}
\end{table}
}

\rev{\subsection{Supervised Training on the Same Instances}\label{app:matchedset}}

{\color{revblue}
To separate the training signal from the size of the training set, we train DIFUSCO on LKH-3 labels for exactly \ours{}'s training instances ($4{,}000$ / $2{,}000$ / $200$), with DIFUSCO's published training recipe, at least as many epochs as \ours{} and at least as many optimizer steps as DIFUSCO's published models, and select the epoch on held-out validation instances. Table~\ref{tab:matchedset} reports the result under DIFUSCO's tuned MCTS configuration. On the same instances, \ours{} is ahead of DIFUSCO trained on solver labels at every scale, by $0.39$, $0.04$ and $0.56$ points at TSP-500, TSP-1000 and TSP-10000.

\textbf{Training cost.} On our reference machine (Section~\ref{sec:settings}), target or label generation plus training takes $34.2$, $22.6$ and $14.9$\,h for \ours{} at TSP-500, TSP-1000 and TSP-10000 ($56.8$ and $49.2$\,h cumulative at TSP-1000 and TSP-10000, including the stages they are fine-tuned from). For DIFUSCO it takes $227.8$, $360.0$ and $456.7$\,h with its published training sets, and $25.4$, $29.1$ and $39.1$\,h on \ours{}'s instances ($64.5$\,h cumulative at TSP-10000). LKH-3 labels are generated with $36$ parallel processes, and DIFUSCO at TSP-10000 is trained on an NVIDIA L40S, since it does not fit on the RTX 3090. The forward passes that compute the heatmaps at each refresh of \ours{} take about $15$, $11$ and $12$\,s per refresh and are negligible. Validation and test-time inference are excluded on both sides.

\begin{table}[htbp]
\centering\color{revblue}
\caption{\textbf{Supervised training on \ours{}'s instances.} Gap (\%) as mean $\pm$ standard deviation over $5$ decoding seeds, and recall (\%) of the optimal successor.}
\label{tab:matchedset}
\vspace{2mm}
\setlength{\tabcolsep}{6pt}
\renewcommand{\arraystretch}{1.0}
\footnotesize
\begin{adjustbox}{max width=\textwidth}
\begin{tabular}{@{\hspace{6pt}}l|rrr|rrr@{\hspace{6pt}}}
\toprule
\multirow{2}{*}{\textsc{Model}} & \multicolumn{3}{c|}{\textsc{Gap (\%)}} & \multicolumn{3}{c}{\textsc{R@1 / R@2 / R@5}} \\
 & \textsc{TSP-500} & \textsc{TSP-1000} & \textsc{TSP-10000} & \textsc{TSP-500} & \textsc{TSP-1000} & \textsc{TSP-10000} \\
\midrule
DIFUSCO, published training set & $0.403 \pm 0.010$ & $0.580 \pm 0.008$ & $2.350 \pm 0.030$ & 46.4 / 83.5 / 96.8 & 45.1 / 81.6 / 96.7 & 46.4 / 81.2 / 96.6 \\
DIFUSCO, \ours{}'s instances    & $0.620 \pm 0.013$ & $0.587 \pm 0.010$ & $1.658 \pm 0.017$ & 45.8 / 83.4 / 98.9 & 44.8 / 81.6 / 98.3 & 47.2 / 85.4 / 99.5 \\
\ours{}                         & \best{$0.230 \pm 0.015$} & \best{$0.550 \pm 0.010$} & \best{$1.100 \pm 0.025$} & 47.5 / 84.6 / 99.2 & 47.8 / 85.6 / 99.4 & 47.4 / 84.8 / 99.2 \\
\bottomrule
\end{tabular}
\end{adjustbox}
\end{table}
}

\rev{\subsection{Non-Uniform Instances}\label{app:ood}}

{\color{revblue}
Clustered, explosion and implosion instances are generated with the generator functions of INViT~\citep{invit}, with $128$ instances at TSP-500 and TSP-1000 and $16$ at TSP-10000, each set drawn with its own fixed seed. Reference objectives are computed with Concorde at TSP-500 and TSP-1000, where all instances are solved to proven optimality, and with LKH-3 at TSP-10000. Every method is evaluated with exactly the checkpoint, MCTS configuration and budget it uses on uniform instances. Instances are normalized to the unit square in the same way as the uniform test sets.
}

\rev{\subsection{TSPLIB Results per Instance}\label{app:tsplib}}

{\color{revblue}
Tables~\ref{tab:tsplib-medium} and~\ref{tab:tsplib-large} report the per-instance results summarized in Table~\ref{tab:tsplib}. Baseline results are reproduced from \citet{pan2026beyondheatmap}, Table~9; MCTS configurations are those tuned on uniform instances. Coordinates are normalized to the unit square for the network and gaps are computed on the original TSPLIB coordinates against the known optimum.
}

\begin{table}[htbp]
\centering\color{revblue}\scriptsize
\setlength{\tabcolsep}{3pt}
\caption{\textbf{TSPLIB, Medium instances (500--2000 nodes).} Gaps (\%) to the optimal tour length. Baseline results are reproduced from \citet{pan2026beyondheatmap}, Table~9 (MCTS configurations tuned on uniform instances); MESCO uses the same protocol. Best in bold, second best underlined.}
\label{tab:tsplib-medium}
\begin{tabular}{@{\hspace{4pt}}lr|rrrrrrrr|r@{\hspace{4pt}}}
\toprule
\textsc{Instance} & \textsc{Opt.} & \textsc{Zero} & \textsc{Att-GCN} & \textsc{DIMES} & \textsc{UTSP} & \textsc{SoftDist} & \textsc{DIFUSCO} & \textsc{Fast-T2T} & \textsc{GT-Prior} & \ours{} \\
\midrule
u574 & 36,905 & 0.83 & 0.87 & 1.34 & 0.83 & 0.64 & \snd{0.23} & 1.91 & 0.65 & \best{0.18} \\
pcb1173 & 56,892 & 1.66 & 1.45 & 1.28 & 1.54 & 1.30 & 0.72 & \best{0.30} & \snd{0.63} & 0.73 \\
rat783 & 8,806 & 1.10 & 0.92 & 0.98 & 1.28 & 0.89 & \snd{0.41} & 0.78 & 0.51 & \best{0.40} \\
u1432 & 152,970 & 2.42 & 1.12 & 1.25 & 1.13 & 0.89 & \snd{0.70} & 1.55 & 0.86 & \best{0.32} \\
fl1400 & 20,127 & 36.36 & 30.57 & 14.60 & 16.59 & 45.79 & \best{6.92} & 45.91 & 13.90 & \snd{10.60} \\
vm1084 & 239,297 & 6.57 & 7.77 & 6.36 & 3.02 & \best{0.30} & 0.40 & \snd{0.33} & 2.37 & 0.57 \\
rat575 & 6,773 & 1.05 & 0.78 & 1.06 & 0.83 & 0.61 & \snd{0.40} & 1.20 & 0.50 & \best{0.28} \\
vm1748 & 336,556 & 12.26 & 14.57 & 12.32 & 11.90 & 1.47 & 1.45 & \snd{0.69} & 2.16 & \best{0.44} \\
rl1889 & 316,536 & 51.41 & 40.33 & 25.61 & 39.37 & 3.55 & \snd{2.43} & 4.47 & 42.78 & \best{2.18} \\
u724 & 41,910 & 0.90 & 0.47 & 1.00 & 0.97 & 0.60 & \best{0.22} & 1.17 & 0.42 & \snd{0.32} \\
d1291 & 50,801 & 43.28 & 37.89 & 41.67 & 43.26 & 2.41 & \best{1.06} & 2.16 & 47.46 & \snd{1.09} \\
pr1002 & 259,045 & 2.60 & 2.43 & 1.59 & 1.94 & 1.37 & 1.32 & \snd{0.87} & 1.50 & \best{0.72} \\
fl1577 & 22,249 & 33.59 & 24.07 & 35.06 & 32.95 & 30.80 & \snd{16.68} & \best{12.81} & 31.34 & 19.72 \\
nrw1379 & 56,638 & 0.94 & 0.76 & 1.21 & 0.94 & 2.87 & \snd{0.57} & 1.22 & 0.59 & \best{0.38} \\
rl1304 & 252,948 & 31.53 & 25.27 & 25.29 & 25.04 & 3.82 & 1.92 & \snd{1.62} & 17.59 & \best{1.23} \\
d657 & 48,912 & 0.65 & 0.65 & 0.80 & 0.90 & \snd{0.37} & 0.38 & 0.46 & 0.42 & \best{0.35} \\
p654 & 34,643 & 10.01 & 12.18 & \snd{1.64} & 3.58 & 35.76 & 6.13 & \best{0.48} & 2.67 & 11.65 \\
d1655 & 62,128 & 6.98 & 5.50 & 4.21 & 6.20 & 2.99 & 3.59 & 3.71 & \snd{2.93} & \best{1.92} \\
u1817 & 57,201 & 58.39 & 19.31 & 24.61 & 40.92 & 2.86 & \snd{2.42} & 4.27 & 31.35 & \best{1.87} \\
u1060 & 224,094 & 4.16 & 3.78 & 8.34 & 5.70 & 1.67 & \best{0.48} & \snd{0.71} & 2.51 & 0.79 \\
rl1323 & 270,199 & 13.31 & 10.09 & 13.24 & 13.80 & 1.57 & 1.45 & \snd{1.25} & 8.55 & \best{0.98} \\
\midrule
Average & -- & 15.24 & 11.47 & 10.64 & 12.03 & 6.79 & \best{2.38} & 4.18 & 10.08 & \snd{2.70} \\
\bottomrule
\end{tabular}
\end{table}

\begin{table}[htbp]
\centering\color{revblue}\scriptsize
\setlength{\tabcolsep}{3pt}
\caption{\textbf{TSPLIB, Large instances (more than 2000 nodes).} Gaps (\%) to the optimal tour length. Baseline results are reproduced from \citet{pan2026beyondheatmap}, Table~9 (MCTS configurations tuned on uniform instances); MESCO uses the same protocol. Best in bold, second best underlined.}
\label{tab:tsplib-large}
\begin{tabular}{@{\hspace{4pt}}lr|rrrrrrrr|r@{\hspace{4pt}}}
\toprule
\textsc{Instance} & \textsc{Opt.} & \textsc{Zero} & \textsc{Att-GCN} & \textsc{DIMES} & \textsc{UTSP} & \textsc{SoftDist} & \textsc{DIFUSCO} & \textsc{Fast-T2T} & \textsc{GT-Prior} & \ours{} \\
\midrule
u2152 & 64,253 & 3.84 & 3.19 & 4.66 & 23.82 & 3.27 & 2.89 & 5.11 & \best{1.89} & \snd{2.05} \\
u2319 & 234,256 & 2.73 & 0.77 & 1.20 & 0.60 & \snd{0.22} & 0.83 & 1.07 & 0.36 & \best{0.15} \\
pcb3038 & 137,694 & 3.36 & 2.70 & 3.60 & 1.93 & 1.35 & 2.72 & 4.38 & \snd{1.18} & \best{0.91} \\
fl3795 & 28,772 & \snd{22.13} & \best{18.07} & 26.14 & 52.72 & 27.91 & 39.66 & 33.54 & 24.13 & 40.46 \\
pr2392 & 378,032 & 1.77 & 2.77 & 2.37 & 1.86 & 1.86 & 2.54 & 2.17 & \best{0.71} & \snd{0.88} \\
fnl4461 & 182,566 & 2.64 & 2.42 & 2.93 & 1.81 & \snd{0.82} & 2.17 & 3.56 & 1.21 & \best{0.67} \\
d2103 & 80,450 & 3.94 & \snd{2.69} & 4.03 & 7.05 & 3.97 & 3.62 & 4.63 & \best{1.69} & 4.63 \\
rl5934 & 556,045 & 5.85 & 4.17 & 6.07 & 51.63 & \snd{2.66} & 6.89 & 9.15 & 3.33 & \best{2.02} \\
rl5915 & 565,530 & 4.22 & 4.07 & 3.51 & 43.12 & \snd{2.25} & 3.32 & 6.61 & 3.17 & \best{1.70} \\
usa13509 & 19,982,859 & 4.83 & 3.16 & 5.26 & 42.06 & 6.06 & 3.71 & 5.47 & \best{2.07} & \snd{2.36} \\
brd14051 & 469,385 & 4.85 & 2.30 & 4.25 & 8.01 & 3.50 & 2.86 & 5.10 & \snd{2.07} & \best{1.24} \\
d18512 & 645,238 & 4.30 & 2.65 & 3.44 & 8.67 & 2.82 & 2.60 & 4.21 & \snd{1.69} & \best{1.00} \\
rl11849 & 923,288 & 7.67 & 3.44 & 5.48 & 102.17 & \snd{2.74} & 3.30 & 6.17 & 4.24 & \best{1.74} \\
d15112 & 1,573,084 & 5.48 & 2.55 & 3.74 & 25.75 & 2.61 & 2.48 & 4.15 & \snd{1.61} & \best{0.98} \\
\midrule
Average & -- & 5.54 & \snd{3.92} & 5.48 & 26.51 & 4.43 & 5.68 & 6.81 & \best{3.53} & 4.34 \\
\bottomrule
\end{tabular}
\end{table}

\subsection{Generalization to Large-scale CVRP}\label{app:cvrp}
 
The \ours{} framework is not specific to TSP or MCTS. It requires only a sparse candidate set over which a solution decomposes, and a stochastic search that consumes a heatmap and returns complete solutions. To test this, we apply it to the capacitated vehicle routing problem (CVRP), replacing MCTS with ant colony optimization (ACO).
 
\paragraph{Adapting \ours{} to CVRP.} The diffusion model and training objective are left unchanged. Three components differ, all through configuration rather than a separate model. Node features grow from the two coordinates to four, adding normalized demand and a depot indicator, with the positional embedding applied to the coordinates and a separate dense layer to the remaining two. The sparse candidate set is defined over customers only: each customer has $K$ outgoing edges, of which one slot is reserved for a return to the depot and the remainder are its $K-1$ nearest customers, so a solution remains a binary matrix whose rows select a route successor. Target construction calls ACO in place of MCTS. Everything else, including the Bernoulli forward process, the three reverse steps, the AGNN backbone, and the soft-target cross-entropy of Eq.~\eqref{eq:ssl}, is shared with the TSP model.
 
\paragraph{Ensembles from ACO.} We build ensembles with the same ACO and local search implementation used at evaluation, following \citet{ye2023deepaco} and \citet{gfacs}. Each rollout samples its own configuration over the pheromone weight, heuristic weight, evaporation rate and ant count, and runs at a budget far below the one used at decoding. The tours returned are aggregated exactly as in Eq.~\eqref{eq:target}, weighting each rollout by the total distance of its solution.
 
\paragraph{Setup and results.} We train at CVRP-500 from scratch and fine-tune to CVRP-1000, following the same procedure used for TSP, and decode with the ACO and neural-guided local search configuration of \citet{gfacs} at $K=100$ ants and $T=10$ iterations so that our numbers are directly comparable to theirs. Experiments run on a machine with two AMD EPYC 7763 processors ($128$ cores, $256$ threads), $503$\,GiB of RAM and one NVIDIA A100 with $80$\,GiB. Table~\ref{tab:cvrp} reports the results. \ours{} attains gaps of $1.73\%$ and $1.91\%$ against PyVRP, ahead of GFACS at $1.95\%$ and $2.11\%$, under an identical decoding budget at both scales. We report this as evidence that the method transfers rather than as a thorough evaluation of CVRP, for which a broader set of scales and baselines would be required.
 
\begin{table}[H]
\centering
\caption{\textbf{Generalization to large-scale CVRP.} Objectives and gaps are reproduced from \citet{gfacs}, Table~2, with PyVRP as the reference solver; the PyVRP and LKH-3 runtimes are also theirs. All ACO methods, including ours, share the same ACO and local search implementation under an identical budget, and their runtimes are measured on our hardware as the average time to solve a
single instance.}
\label{tab:cvrp}
\vspace{2mm}
\setlength{\tabcolsep}{6pt}
\renewcommand{\arraystretch}{1.0}
\footnotesize
\begin{adjustbox}{max width=\textwidth}
\begin{tabular}{@{\hspace{6pt}}l|rrr|rrr@{\hspace{6pt}}}
\toprule
\multirow{2}{*}{\textsc{Method}} & \multicolumn{3}{c|}{\textsc{CVRP-500}}
 & \multicolumn{3}{c}{\textsc{CVRP-1000}} \\
 & \textsc{Obj.} \dna & \textsc{Gap} \dna & \textsc{Time} \dna
 & \textsc{Obj.} \dna & \textsc{Gap} \dna & \textsc{Time} \dna \\
\midrule
PyVRP    & 62.96 & ---    & 21.0m & 119.29 & ---    & 1.4h \\
LKH-3    & 63.07 & 0.18\% & 18.6m & 119.52 & 0.20\% & 2.1h \\
\midrule
ACO      & 64.62 & 2.63\% & 75s & 122.82 & 2.96\% & 4.06m \\
DeepACO  & 64.49 & 2.43\% & 75s & 122.15 & 2.40\% & 4.06m \\
GFACS    & 64.19 & \snd{1.95\%} & 75s & 121.80 & \snd{2.11\%} & 4.06m \\
\ours{}  & 64.05 & \best{1.73\%} & 75s & \best{121.57} & \best{1.91\%} & 4.06m \\
\bottomrule
\end{tabular}
\end{adjustbox}
\end{table}

\end{document}